\documentclass{fairmeta}
\usepackage{amsmath}
\usepackage{enumerate} 
\usepackage{bm}
\usepackage{algorithm}
\usepackage{floatflt}
\usepackage{algpseudocode}
\usepackage{amsfonts}
\usepackage{amsthm}
\usepackage{newtxtt}
\usepackage{algorithm}
\usepackage{colortbl} 
\usepackage{cleveref}
\usepackage{diagbox} 
\usepackage[utf8]{inputenc}
\usepackage{colortbl}
\usepackage{nicematrix}
\usepackage{makecell}
\usepackage{float}
\usepackage{arydshln}
\usepackage{caption}
\usepackage{subcaption}
\usepackage{tcolorbox}
\usepackage{amssymb}
\usepackage{xspace}
\usepackage{wrapfig}
\usepackage{adjustbox}
\usepackage{tabularx}
\usepackage{booktabs}
\usepackage{mathtools}
\usepackage{wrapfig}
\usepackage{amssymb}
\usepackage{graphicx}

\usepackage{silence}
\makeatletter
\patchcmd{\wrong@fontshape}{\@gobbletwo}{}{}{}
\makeatother
\definecolor{upColor}{RGB}{17,138,21}
\definecolor{downColor}{RGB}{174,36,67}

\newtheorem{theorem}{Theorem}

\newtheorem{remark1}[theorem]{Remark}

\newcommand{\method}{Vision2Radio}

\title{Vision2Radio: Generalizable Radio Propagation Prediction from Multi-View Images}
\author[1]{{Chaozheng Wen}\textsuperscript{$\dagger$}}
\author[1]{{Chenghong Bian}\textsuperscript{$\dagger$}}
\author[1]{Hongze Chen}
\author[1]{Yumeng Zhang}
\author[1]{Jiajia Guo}
\author[1]{Jun Zhang\textsuperscript{*}}
\affiliation[1]{Hong Kong University of Science and Technology}

\contribution{\textsuperscript{$\dagger$}\,Equal contribution\qquad\textsuperscript{*}\,Corresponding author}
\project{\url{https://github.com/wenchaozheng/Vision2Radio}}
\metadata[Correspondence to]{Jun Zhang (\email{eejzhang@ust.hk})}

\begin{document}

\abstract{
Predicting radio propagation in a new indoor environment
typically requires extensive RF measurements or a detailed
scene model with electromagnetic material properties.
Multi-view photographs are more accessible, but provide
only an approximate description of the geometry and do not
fully specify how surfaces interact with radio waves.
We introduce \textbf{Vision2Radio}, which learns to predict radio
responses from posed multi-view RGB images without explicitly
estimating electromagnetic material parameters.
Our central idea is to connect scene-wide propagation modeling
with receiver-centered directional reasoning.
Photo-derived geometry and visual features form a reusable
representation conditioned on a transmitter (TX).
Receiver (RX) queries combine this global context with
geometric support organized by direction and distance to
predict path gain (PG) and normalized power angular spectra
(PAS).
Cross-scene training enables prediction in held-out indoor
scenes without target-scene RF measurements or parameter updates.
Reusing the representation across RX locations supports
dense three-dimensional radio mapping without explicit
propagation-path tracing at inference.
On held-out simulated scenes, Vision2Radio reduces PG MAE
by approximately 42\% relative to ray tracing operating
on the same visual reconstruction.
Experiments with real-world RF measurements further
evaluate scene-specific adaptation of the pretrained
propagation model.

}

\maketitle
\edef\restoreparagraphpenalties{\clubpenalty=\the\clubpenalty\relax\widowpenalty=\the\widowpenalty\relax}
\clubpenalty=10000\relax
\widowpenalty=10000\relax

\begin{figure}[!htbp]
\centering
    \includegraphics[width=\linewidth]{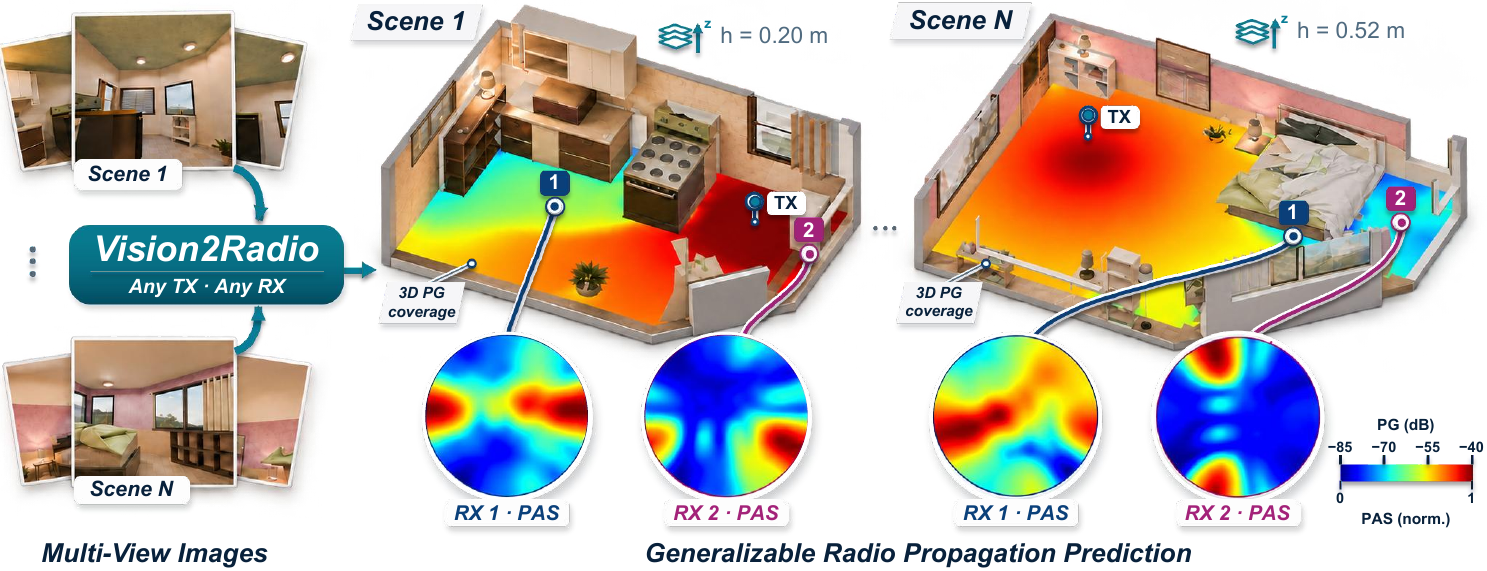}

    \caption{%
      \textbf{Vision2Radio} predicts PG and PAS for arbitrary TX/RX
      locations in unseen scenes from multi-view images.
      PG coverage is illustrated at heights of $0.20\,\mathrm{m}$
      and $0.52\,\mathrm{m}$ in Scenes~1 and~$N$, respectively,
      while PAS is queried by RX position and orientation.
    }
    \label{fig:teaser}
\end{figure}

\section{Introduction}
\label{sec:intro}

The geometry and materials of an indoor environment, besides shaping the visual appearance, also provide essential clues of the propagation laws of radio signals.
Predicting this propagation supports wireless coverage planning,
antenna beam selection, and indoor
localization~\citep{chen2025rfscape,yang2026graf}.
These applications require information about both the power received
at different locations and the directions from which signals arrive.
Obtaining such information for a new environment, however, often
entails extensive radio-frequency (RF) measurements or a carefully
constructed physical scene model.

Ray tracing (RT) provides a widely used computational alternative
to direct measurements~\citep{hoydis2023sionna}.
It simulates how signals interact with surfaces using a 3D scene
model annotated with electromagnetic material properties.
Preparing these inputs requires scene acquisition, geometric
processing, and material characterization, while tracing multiple
surface interactions can be computationally demanding.
The resulting predictions also depend on the fidelity of the
scene model: errors in geometry or material parameters can change
the predicted propagation paths and received power.
Accurate prediction therefore depends on more than an efficient
simulator; it also requires an adequate description of the environment.

Advances in image-based 3D reconstruction provide a more accessible
way to obtain scene geometry~\citep{liu2026worldmirror}, making
multi-view RGB images an attractive input for radio propagation
prediction.
Learning-based RF methods have also reduced the need to specify
every physical detail by fitting neural scene representations to
RF measurements~\citep{zhao2023nerf2,11044513}.
Visual information can further reduce the measurement burden:
RFCanvas combines visual priors with a small set of RF measurements
to optimize its scene representation~\citep{chen2024rfcanvas}.
These approaches nevertheless rely on RF observations to fit the
target environment.
Other methods demonstrate cross-scene generalization from supplied
geometry and material
attributes~\citep{hehn2025wigatr,wen2026point2radio}.
Our focus is to extend this capability to scene representations
estimated from images, where both geometry and material information
are uncertain.

Feed-forward neural rendering methods such as RenderFormer
demonstrate that global illumination can be predicted in unseen
scenes without per-scene
optimization~\citep{zeng2025renderformer}.
This motivates learning transferable radio propagation from
paired visual observations and simulated radio responses,
allowing new environments to be queried through image-derived
scene representations.

\begin{figure}[!htbp]
    \centering
    \includegraphics[width=\textwidth]{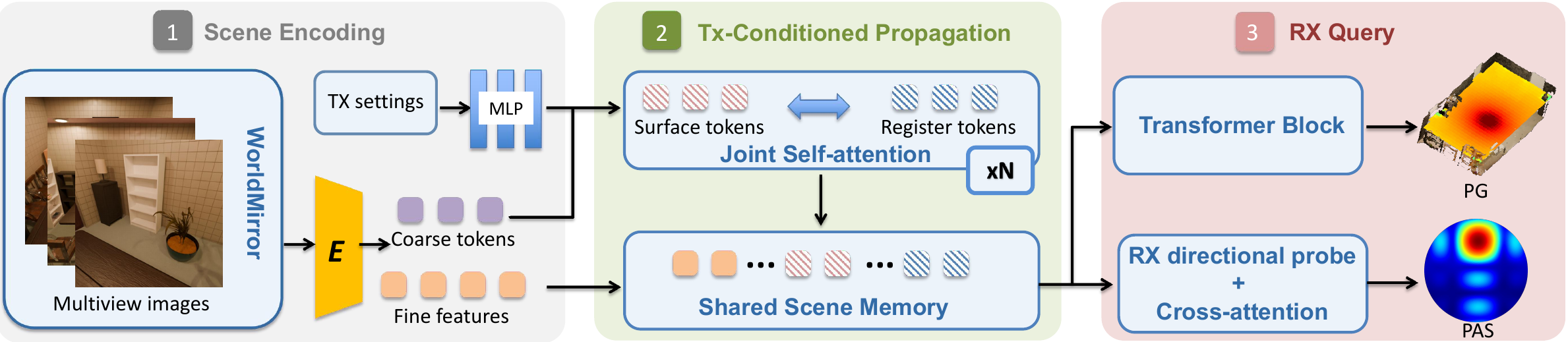}
    \caption{
    Overview of \method.
    Multi-view images are encoded into coarse surface tokens and
    fine surface features.
    TX-conditioned surface tokens interact with learnable register
    tokens through joint self-attention, forming a shared scene
    memory together with the refined fine features.
    RX queries reuse this memory to predict PG and normalized PAS.
    For PAS prediction, an RX-centered directional probe organizes
    surface features by direction and distance, while directional
    queries attend to the register tokens.
    A fixed array-response operator converts the predicted PAS
    into the displayed spatial spectrum.
    }
    \label{fig:pipeline}
\end{figure}

We introduce \method, as shown in Fig. \ref{fig:teaser}, which transforms multi-view RGB images,
with known camera intrinsics and metric poses, into a queryable
radio field. 
Our central idea is to combine scene-wide propagation modeling
with receiver-centered decoding, preserving the geometric
detail needed to predict the angular distribution of received
power.
The model integrates reconstructed surfaces, visual features,
and estimated material priors into a representation conditioned
on a transmitter (TX).
Receiver (RX) queries predict path gain (PG), describing signal
attenuation, and a normalized power angular spectrum (PAS),
describing received power across arrival directions.
Cross-scene pretraining supports prediction in held-out scenes
without target-scene RF measurements or parameter updates.
As shown in Fig.~\ref{fig:pipeline}, the shared scene--TX
representation enables repeated RX queries and dense radio
mapping without explicit propagation-path tracing at inference.

Our contributions are summarized as follows.
\begin{itemize}
    \item We propose the problem of zero-shot radio field prediction for unseen indoor environments from posed multi-view RGB images, which offers a practical foundation for diverse wireless applications without costly new-scene RF measurements or detailed, extensive scene geometric and material specifications.  We formulate two complementary wireless prediction tasks -- PG for power-scale prediction and PAS for spatial-information prediction -- and introduce a tailored reformulation for efficient PAS prediction.

    \item We decouple the radio field prediction into scene-wide propagation modeling and receiver-centered directional reasoning. The former translates the RGB inputs into a TX-conditioned scene representation, characterized by reconstructed geometry, visual and estimated material features. The latter predicts PG and PAS at queried RX locations through feed-forward decoding that could accommodate representation imperfections. Importantly, this framework also allows  efficient multi-query inference in unseen environments, by reusing scene representation and avoiding repeated processing across RX locations.

    \item We demonstrate lower PG error and higher
    spatial-spectrum similarity than RT using the same visual
    reconstruction and material priors, and further evaluate
    scene-specific adaptation using real-world RF measurements.
\end{itemize}

\section{Preliminaries}
\label{sec:preliminaries}

\subsection{Path Gain}
\label{sec:pg_prelim}

PG measures the ratio between received and transmitted power.
For a TX at $\mathbf t$ and an RX at $\mathbf r$, let
$P_{\mathrm t}$ and $P_{\mathrm r}(\mathbf r\mid\mathbf t)$
denote the transmitted and received power under a fixed radio
configuration.
The linear gain $G$ and its decibel representation $g$ are
\begin{equation}
G(\mathbf r\mid\mathbf t)
= \frac{P_{\mathrm r}(\mathbf r\mid\mathbf t)}{P_{\mathrm t}},
\qquad
g(\mathbf r\mid\mathbf t) = 10\log_{10} G(\mathbf r\mid\mathbf t).
\label{eq:pg_definition}
\end{equation}
Lower PG indicates greater attenuation.
In indoor environments, propagation interactions with surrounding
surfaces make PG depend on both the TX--RX geometry and scene
materials.
Evaluating PG across RX locations produces a radio coverage map
for a fixed TX.

\subsection{Power Angular Spectrum}
\label{sec:pas_prelim}

PAS describes how received power is distributed across
arrival directions.
An antenna array reveals this directional structure
through a spatial spectrum.
For azimuth $\varphi$ and elevation $\beta$ in array-local
coordinates, the normalized spatial spectrum is
\begin{equation}
S(\varphi,\beta)
= \mathcal N\!\Bigl(\mathbb E\bigl[
  \lvert\mathbf b(\varphi,\beta)^H\mathbf y\rvert^2
\bigr]\Bigr),
\label{eq:prelim_spatial_spectrum}
\end{equation}
where $\mathbf y$ is the received array-signal vector,
$\mathbf b$ contains unit-norm steering weights,
and $H$ denotes conjugate transpose.
The expectation averages over signal realizations,
and $\mathcal N$ applies per-spectrum min--max normalization.
Our model predicts normalized angular power fractions,
which a fixed array-response operator converts into
the spatial spectrum used for evaluation.

The displayed spectrum samples the front hemisphere
on a $90\times360$ elevation--azimuth grid.
It can also be shown on a unit disk~\citep{yang2026graf}.
With elevation measured from the array plane,
a direction maps to
$(u,v)=(\cos\beta\cos\varphi,\cos\beta\sin\varphi)$.
Azimuth determines the polar angle, while elevation
determines the radial position.
The array-normal direction lies at the center,
and directions approaching the array plane lie near
the rim.

\section{Related Work}
\label{sec:related}

\paragraph{Scene-specific RF modeling.}
Learning a radio field from measurements enables prediction at
unmeasured locations within an environment.
Gaussian-based methods, including
WRF-GS~\citep{11044513} and
GSRF~\citep{yang2025gsrf}, provide efficient representations
for spatial-spectrum synthesis.
Visual reconstruction has also been incorporated into RF modeling
to recover scene geometry and support 3D radio
mapping~\citep{zhang2026rf3dgs,wen2026urfgs}, while
geometric-algebra attention has been used to model propagation
interactions~\citep{shen2026gaigs}.
These approaches fit RF representations using observations
from the target environment to support prediction at
unmeasured locations within it.

\paragraph{Cross-scene RF prediction.}
Geometry-conditioned methods, including
Wi-GATr~\citep{hehn2025wigatr} and
Point2Radio~\citep{wen2026point2radio}, learn transferable
propagation models from explicit 3D scene descriptions.
GRaF~\citep{yang2026graf} instead synthesizes spatial spectra
conditioned on reference spectra from nearby TX locations,
enabling cross-scene inference without retraining while
requiring RF observations from the target scene.
\method\ studies cross-scene PG and normalized PAS prediction
from calibrated multi-view images, combining scene-wide
propagation modeling with receiver-centered directional decoding.
In the zero-shot setting, prediction requires neither
target-scene RF measurements nor scene-specific parameter updates.

\section{Method}
\label{sec:method}

\method\ transforms multi-view RGB images into a reusable, queryable
radio field for unseen indoor scenes.
Our central idea is to combine scene-wide propagation modeling with
receiver-centered decoding to predict PG and normalized PAS.

\subsection{Problem Formulation and Overview}
\label{sec:method_overview}

\paragraph{Task.}
The input consists of multi-view RGB images of an indoor scene,
known camera intrinsics, and metric camera poses.
Given a TX position $\mathbf t$ and carrier frequency $f$, we seek
to predict PG and normalized PAS at any queried RX position
$\mathbf r$ in the scene.
A specified RX orientation determines the array readout of the
predicted PAS.
All positions are expressed in a common metric frame.
The model is pretrained across scenes using simulated radio
supervision; zero-shot evaluation uses held-out scenes without
target-scene RF measurements or parameter updates.
Queries across RX locations produce dense three-dimensional radio
maps, while queries at specified RX orientations provide spatial
spectra.

\paragraph{Overview.}
As shown in Fig.~\ref{fig:pipeline}, the computation has three stages.
First, a frozen visual frontend reconstructs surface geometry and
extracts visual features.
A hierarchical encoder converts this surface representation
$\mathcal S$ into coarse scene tokens and fine surface features.
Second, a TX-conditioned propagation network models scene-wide
interactions among coarse tokens and combines the resulting global
context with fine surface features.
Third, separate PG and PAS decoders combine this shared representation
with local geometric support at the requested RX location:
\begin{equation}
\begin{gathered}
F_{\mathbf t,f} = T\bigl(E(\mathcal S),\mathbf t,f\bigr),\\[3pt]
\widehat g = D_{\mathrm{PG}}(F_{\mathbf t,f},\mathbf r),\qquad
\widehat{\mathbf q} = D_{\mathrm{PAS}}(F_{\mathbf t,f},\mathbf r).
\end{gathered}
\label{eq:method_factorization}
\end{equation}
Here, $E$ is the surface encoder and $T$ is the propagation network.
The PG decoder predicts PG in dB, $\widehat g$, using local geometric
support, features along the TX--RX segment, and global context.
The PAS decoder organizes fine surface features by direction and
distance around the RX to predict normalized angular power fractions,
$\widehat{\mathbf q}$.
A fixed array-response operator $\mathcal A_{\mathbf R}$ converts
these fractions into the normalized spatial spectrum
$\widehat{\mathbf S}
=\mathcal A_{\mathbf R}(\widehat{\mathbf q})$.
Here, $\mathbf R$ maps array-local directions into the world frame.
The PAS grid is defined in the world frame; known coordinate
transforms align reconstructed geometry and direction queries
with this frame.
The scene encoding is reused across TX positions, and the scene--TX
field $F_{\mathbf t,f}$ is reused across RX queries for a fixed TX
and frequency.

\subsection{Hierarchical Surface Encoding}
\label{sec:scene_representation}

We use a frozen WorldMirror frontend~\citep{liu2026worldmirror}
to recover surface samples and visual features from the input images.
The resulting representation includes positions, normals, RGB,
visual features, estimated surface areas, and reconstruction confidence.
These attributes combine reconstructed geometry and visual information
for propagation prediction.

An MLP embeds the surface attributes, followed by sparse convolutions
and spatial pooling.
We retain fine surface features and aggregate them into coarse tokens
for scene-wide interaction.
The number of coarse tokens depends on the occupied spatial cells,
subject to a fixed token budget.
The implementation uses a 6\,cm fine voxel grid and at most 1,536
coarse tokens.
Each fine feature retains its position, normal, confidence, and
coarse-parent index.

\subsection{TX-Conditioned Propagation Modeling}
\label{sec:propagation_modeling}

For a TX position $\mathbf t$ and carrier frequency $f$, we add a
TX-relative embedding to each coarse token.
This embedding includes the TX-to-surface direction, log distance,
normal alignment, frequency, and scene scale.
We concatenate the conditioned surface tokens with 32 learned
register tokens, each augmented with the mean conditioned scene feature.
Eight Transformer blocks apply joint self-attention to this combined
sequence using 3D rotary positional encoding.
This allows surface and register tokens to interact within and across
the two groups.
Surface tokens are anchored at their positions and registers at the TX.

After scene-wide interaction, each fine surface sample gathers the
updated feature of its coarse parent.
An MLP combines this feature with the retained fine feature and
their relative position to form the shared scene--TX representation.
The coarse features and registers provide global context, while
the fine features preserve surface detail for receiver queries.
The network models these interactions without explicit
propagation-path tracing.

\subsection{Receiver-Centered Decoding}
\label{sec:receiver_decoding}

\paragraph{PG prediction.}
An RX embedding encodes its position, the TX position, their relative
direction and distance, and frequency.
Geometry-aware attention first aggregates the 32 nearest fine
surface features.
The PG branch additionally attends to the 16 coarse tokens nearest
the finite TX--RX segment.
This aggregation provides geometric information along the link
using distances to the TX--RX segment.
Three cross-attention blocks then query the global surface tokens
and registers, and an MLP predicts PG through an affine dB readout.
For cell-averaged supervision, predictions at four within-cell
locations are averaged in linear gain before conversion to dB.

\paragraph{Receiver-centered directional probes.}
The PAS branch uses its own RX query module to aggregate nearby
fine features and global context.
To retain directional information, we also organize fine surface
features around each RX on a spherical grid.
Features are bilinearly assigned by their RX-to-surface directions
and softly assigned to four radial layers using log distance.
The projection uses reconstruction confidence and distance-based
weights, normalized within each angular bin before applying the
radial weights.
Each angular bin and radial layer stores a weighted feature average
and an accumulated support weight.
This produces a $15\times60$ probe with four radial layers,
retaining surfaces at multiple distances along a direction.

For a requested world-frame arrival direction $\boldsymbol\omega$,
we sample the probe and combine it with the PAS branch's RX feature
and an encoding of the direction, its alignment with the RX-to-TX
direction, and TX--RX distance.
Cross-attention to the global registers supplies additional scene
context, and an MLP predicts an angular logit.
The probe resolution is independent of the output angular resolution.

\paragraph{PAS prediction and array readout.}
We normalize the angular logits with solid-angle weights to obtain
power fractions $\widetilde{\mathbf q}$ over the full sphere.
A learned gate combines this distribution with a component pointing
toward the TX:
\begin{equation}
\widehat{\mathbf q}
= (1-\alpha)\widetilde{\mathbf q} + \alpha\mathbf e_{\mathrm{TX}},
\qquad
\alpha = \sigma\!\bigl(\mathrm{MLP}_{\mathrm{gate}}(\mathbf h_{\mathrm{PAS}})\bigr).
\label{eq:angular_prediction}
\end{equation}
Here, $\mathbf h_{\mathrm{PAS}}$ is the PAS branch's RX feature,
$\mathrm{MLP}_{\mathrm{gate}}$ is the gating network, and
$\mathbf e_{\mathrm{TX}}$ is one-hot at the angular bin pointing
toward the TX.
This learned directional component requires no visibility labels;
its weight is learned through angular supervision.

For a specified RX orientation, the fixed array-response operator
specified in Section~\ref{v2rsupp:sec:simulation} converts these angular power
fractions into a spatial spectrum.
The implementation uses a $4\times4$ array with half-wavelength
element spacing and min--max normalizes each resulting spectrum
for comparison and visualization.
The operator accounts for RX orientation and array response when
producing the displayed hemisphere spectrum.
PG and PAS use separate supervised decoders over the shared scene--TX
representation.
The PG decoder predicts signal attenuation, while the PAS decoder
predicts normalized angular structure.

\subsection{Training and Inference}
\label{sec:training_inference}

\paragraph{Cross-scene training.}
The visual frontend remains fixed.
We first learn the radio representation with PG supervision and
interleaved angular supervision, followed by PG-only training over
complete passes through the PG data.
We then freeze the shared field and refine the PG and PAS readouts
separately.
The PG readout copies the pretrained RX module and adds a segment
branch with a zero-initialized output projection.
The PAS readout retains and freezes its pretrained RX module.
Its probe projections, angular decoder, and directional mixture
gate are initialized anew and trained over the frozen field.

PG training minimizes absolute dB error on positive linear-gain
labels and uses a separate suppression penalty for zero-valued
simulation labels.
A continuation stage also matches labeled PG differences between
adjacent RX cells and paired TX positions.
The observation rule, weights, and sampling schedule are specified
in Section~\ref{v2rsupp:sec:training}.

For links with positive reference angular power, PAS training
combines SSIM and MSE on the normalized array spectra with KL
divergence on angular power fractions:
\begin{equation}
\mathcal L_{\mathrm{PAS}}
= 1 - \operatorname{SSIM}(\widehat{\mathbf S},\mathbf S^*)
  + \operatorname{MSE}(\widehat{\mathbf S},\mathbf S^*)
  + 0.01\,D_{\mathrm{KL}}(\mathbf q^*\,\Vert\,\widehat{\mathbf q}),
\label{eq:angular_loss}
\end{equation}
where $\mathbf q^*$ is the normalized target angular distribution
and $\mathbf S^*=\mathcal A_{\mathbf R}(\mathbf q^*)$.
The objective is averaged over valid training links.
Both spectrum terms compare prediction and target under the same
array operator and normalization.
The selected PAS model uses this objective without a neighborhood loss.

\paragraph{Zero-shot inference and scene-specific adaptation.}
Zero-shot inference caches the surface encoding and constructs a
field for each TX setting, without target-scene RF measurements or
parameter updates.
RX queries produce PG values or directional spectra; querying a
spatial grid yields a 3D radio map.
Scene-specific adaptation uses real-world RF measurements together
with the geometry available in each dataset.
The updated parameters and measurement budgets are specified in
the corresponding experiments.

\section{Experiments}
\label{sec:experiments}

We evaluate zero-shot prediction and scene-specific adaptation
on simulated indoor scenes, followed by adaptation to real-world
RF measurements.
Component studies and runtime comparisons assess the architecture
and computational efficiency.

\subsection{Cross-Scene Prediction from Images}
\label{sec:exp_simulated}

\paragraph{Experimental setup.}
We use furnished indoor scenes from LUMEN~\citep{lumen2026},
which provides multi-view RGB images, calibrated cameras,
and original scene geometry with varied layouts and furniture.
We assign RF material classes to the original geometry and
generate PG and PAS supervision at 3.5\,GHz using
Sionna RT~\citep{hoydis2023sionna}.
The model operates on geometry and visual features reconstructed
from images.
Material mappings and simulation settings are provided
in Sections~\ref{v2rsupp:sec:materials}--\ref{v2rsupp:sec:simulation}.

The dataset contains 230 training, 46 validation, and 53 test
scenes, with no scene overlap between splits.
Each scene provides 12 RGB images with known camera intrinsics
and metric poses.
Across all splits, the generated RF dataset contains 84,224
PG maps, comprising approximately 1.38 billion grid-cell
power-gain values, and 196,608 PAS samples for TX--RX pairs.
The visual frontend remains frozen during radio-model training,
and model selection uses the validation scenes.

\paragraph{Baselines and metrics.}
We compare with Sionna RT,
Point2Radio~\citep{wen2026point2radio}, and
Wi-GATr~\citep{hehn2025wigatr}.
RT uses image-reconstructed geometry with estimated RF
material assignments, evaluating physical simulation
when the original scene model is unavailable.
Learned baselines use the same visual reconstruction
and training split.
Point2Radio uses an adapted Fourier direction head for PAS,
while Wi-GATr is evaluated on PG only.
We report cell-averaged PG MAE in dB and spatial-spectrum SSIM,
using identical test queries, validity masks, and spectrum
normalization across methods.
Baseline adaptations, training schedules, and metric
configurations are detailed in Sections~\ref{v2rsupp:sec:simulation}--\ref{v2rsupp:sec:baseline-protocols}.

\paragraph{Zero-shot prediction.}
Table~\ref{tab:exp_zero_shot} reports results on 53 unseen
scenes without target-scene RF measurements or parameter updates.
\method{} achieves a PG MAE of 1.597\,dB, reducing error
by 41.6\% relative to RT and 12.0\% relative to Wi-GATr.
It also achieves the highest spatial-spectrum SSIM of 0.8831.
These results support learning transferable propagation
from image-derived scene representations for both power
and directional prediction.

\begin{table}[htbp]
    \centering
    \captionsetup{width=.74\linewidth}
    \small
    \setlength{\tabcolsep}{5pt}
    \caption{
    Zero-shot prediction on 53 unseen simulated scenes
    using inputs derived from the same visual reconstruction.
    }
    \label{tab:exp_zero_shot}
    \begin{tabular*}{.74\linewidth}{@{\extracolsep{\fill}}lcc@{}}
        \toprule
        Method & PG MAE (dB)$\downarrow$
        & Spectrum SSIM$\uparrow$ \\
        \midrule
        Sionna RT   & 2.735          & 0.8531 \\
        Point2Radio & 2.690          & 0.6353 \\
        Wi-GATr     & 1.814          & -- \\
        \method{}   & \textbf{1.597} & \textbf{0.8831} \\
        \bottomrule
    \end{tabular*}
\end{table}

\begin{figure}[!htbp]
    \centering
    \includegraphics[width=\linewidth]
    {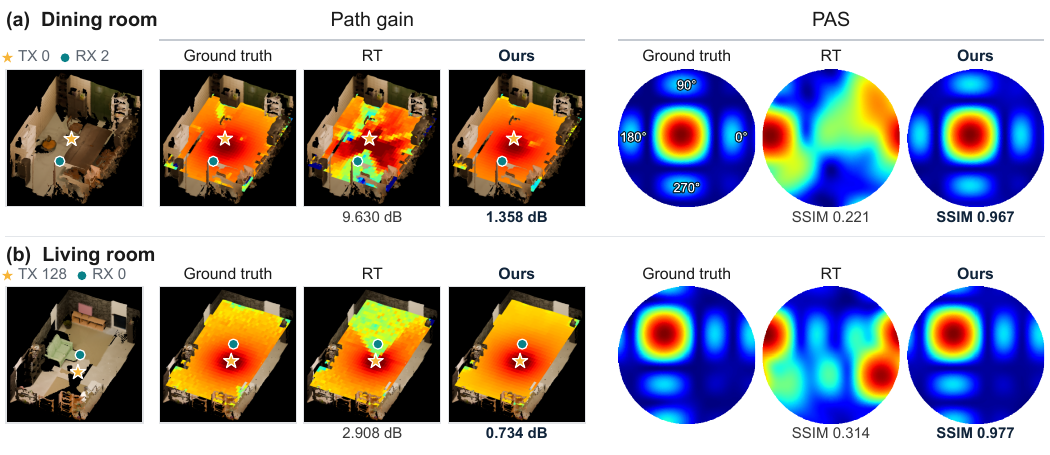}
    \caption{
    PG maps and spatial spectra for two selected links in unseen rooms.
    For each PAS link, we computed an additional PG slice at the same TX,
    outside the TX sample in Table~\ref{tab:exp_zero_shot}. Labels report PG MAE on the slice
    and spectrum SSIM at the indicated RX. All methods share the queries, orientations and display scales.
    }
    \label{fig:exp_simulated}
\end{figure}

Figure~\ref{fig:exp_simulated} visualizes PG maps and spatial
spectra in two held-out rooms, showing power variation across
each layout and angular structure at selected RX locations.

\paragraph{Scene-specific adaptation.}
We evaluate adaptation in eight validation scenes excluded
from pretraining, using budgets of 32, 128, and 512
TX--RX links per scene.
Each budget includes internal validation observations.
Methods share the same support observations and 256 fixed
test links per scene, with disjoint support and test TX locations.

For \method{}, we freeze the pretrained network and fit
a residual adapter.
NeRF2~\citep{zhao2023nerf2} is evaluated on PG and PAS;
WRF-GS+~\citep{wen2026wrfgsplus} and
GAI-GS~\citep{shen2026gaigs} are evaluated on spatial spectra.
Trainable methods use at most 2,000 optimizer updates,
with checkpoint selection on support-internal validation.
Training configurations are provided in Section~\ref{v2rsupp:sec:baseline-protocols}.
Table~\ref{tab:exp_scene_adaptation} averages results equally
across scenes.
PG here measures point gain at RX locations, whereas
Table~\ref{tab:exp_zero_shot} uses cell-averaged gain.

With 512 observations, adaptation reduces PG MAE from
5.488\,dB to 3.765\,dB and increases spectrum SSIM
from 0.779 to 0.812.
The adapted model achieves higher spectrum similarity
than the evaluated per-scene methods at every budget.
For PG, the zero-shot model performs best at 32 observations,
while adaptation gives the lowest error at 128 and 512.
These results demonstrate the value of reusing cross-scene
knowledge when fitting a new environment.

\begin{table}[htbp]
    \centering
    \captionsetup{width=.94\linewidth}
    \small
    \setlength{\tabcolsep}{5pt}
    \caption{
    Scene-specific adaptation in eight simulated scenes.
    Budgets include internal validation observations.
    Results are scene-averaged PG MAE and spatial-spectrum SSIM
    on shared test links.
    The zero-shot reference uses no target-scene measurements.
    }
    \label{tab:exp_scene_adaptation}
    \begin{tabular*}{.94\linewidth}{@{\extracolsep{\fill}}lcccccc@{}}
        \toprule
        & \multicolumn{3}{c}{PG MAE (dB)$\downarrow$}
        & \multicolumn{3}{c}{Spectrum SSIM$\uparrow$} \\
        \cmidrule(lr){2-4}
        \cmidrule(lr){5-7}
        Budget & 32 & 128 & 512 & 32 & 128 & 512 \\
        \midrule
        NeRF2
        & 10.477 & 9.806 & 9.189
        & 0.448 & 0.452 & 0.453 \\
        WRF-GS+
        & -- & -- & --
        & 0.487 & 0.537 & 0.555 \\
        GAI-GS
        & -- & -- & --
        & 0.514 & 0.530 & 0.557 \\
        \midrule
        \method{} (zero-shot)
        & \textbf{5.488} & 5.488 & 5.488
        & 0.779 & 0.779 & 0.779 \\
        \method{} (adapted)
        & 6.090 & \textbf{5.462} & \textbf{3.765}
        & \textbf{0.795} & \textbf{0.789} & \textbf{0.812} \\
        \bottomrule
    \end{tabular*}
\end{table}

\subsection{Evaluation on Real-World RF Measurements}
\label{sec:exp_real}

Real-world measurements evaluate whether the pretrained model
remains useful beyond the simulated training distribution.
PG and PAS are evaluated separately according to the inputs
and annotations available in each dataset.
The fitting and evaluation sets contain disjoint measurement records.

\begin{figure}[H]
    \centering
    \begin{minipage}[c]{.635\linewidth}
        \includegraphics[width=\linewidth]{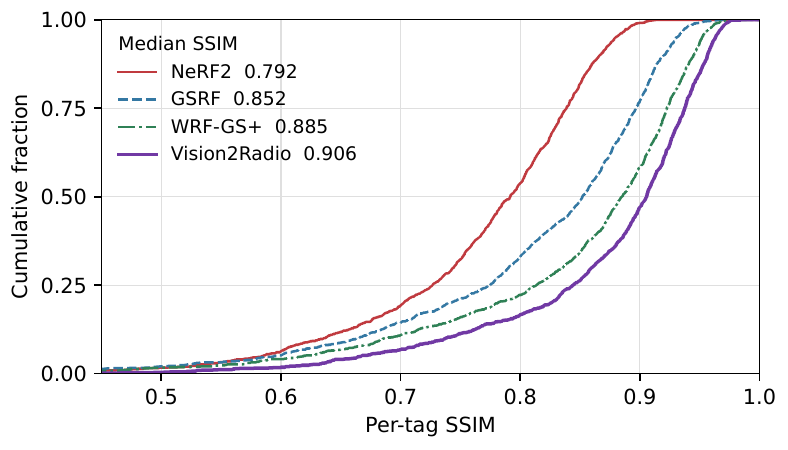}
    \end{minipage}\hfill
    \begin{minipage}[c]{.335\linewidth}
    \captionsetup{justification=raggedright,singlelinecheck=false,skip=0pt}
    \caption{Cumulative distributions of per-tag spatial-spectrum SSIM on the
    NeRF2 RFID dataset. Baseline curves show archived results for NeRF2
    \citep{zhao2023nerf2}, GSRF \citep{yang2025gsrf}, and WRF-GS+
    \citep{wen2026wrfgsplus}. The legend gives median SSIM to three decimal places.}
    \label{fig:exp_real_pas_cdf}
    \end{minipage}
\end{figure}

\paragraph{PAS prediction.}
The NeRF2 RFID dataset \citep{zhao2023nerf2} provides one spatial spectrum
per tag, measured by a fixed $4\times4$ receiver array at a nominal
carrier frequency of 915\,MHz. The available scene input is a point cloud rather than calibrated multi-view images. After registering the scene point cloud to the RFID measurement frame (Section~\ref{v2rsupp:sec:rfid}), we freeze the \method{} checkpoint from
Table~\ref{tab:exp_zero_shot} and fit a position-conditioned residual on
4,898 training tags for 200 epochs. Across the 1,225 test tags,
\method{} achieves a median SSIM of 0.9056 (Fig.~\ref{fig:exp_real_pas_cdf})
and a mean of 0.8742.

\begin{figure}[H]
    \centering
    \input{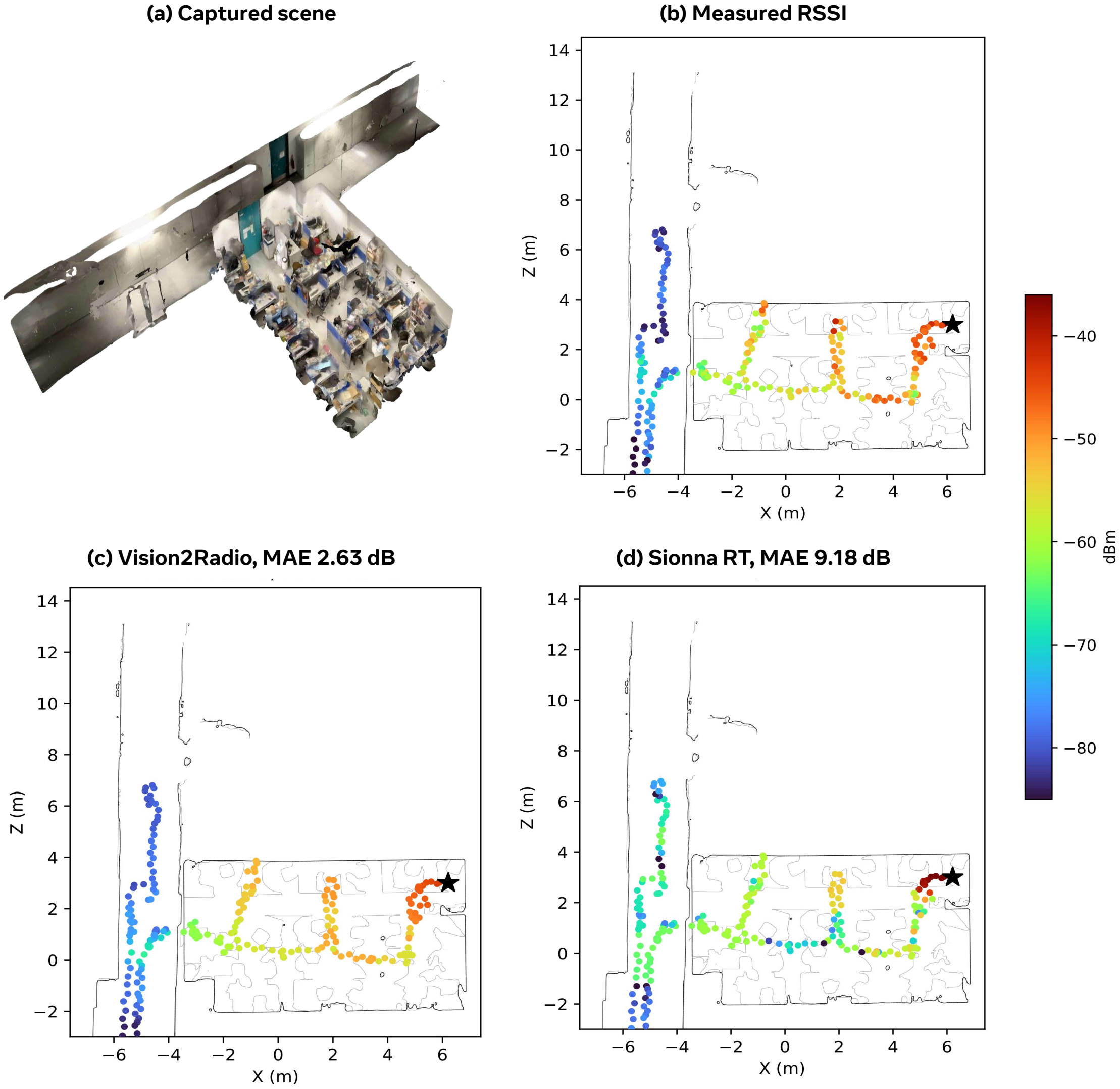}
    \caption{
    Received-power prediction in a real laboratory and corridor.
    The measured and predicted RSSI maps use the same locations,
    horizontal projection, and color scale. Black stars mark the TX.
    MAEs use 61 test records from the same trajectory. The fitting budget was selected on these records (Section~\ref{v2rsupp:sec:rssi}).
    }
    \label{fig:exp_real_pg}
\end{figure}

\paragraph{Measured received-power prediction.}
We further evaluate received-power prediction in a real
laboratory connected to a corridor.
Figure~\ref{fig:exp_real_pg}(a) shows the captured scene,
and Fig.~\ref{fig:exp_real_pg}(b) visualizes the measured
RSSI along the acquisition trajectory.
The measurements exhibit substantial spatial variation,
with lower received power along the corridor than in
much of the laboratory.

The captured mesh provides the geometric input for this
experiment.
We freeze the propagation field and fit the PG readout using
target-scene measurements. We compare its RSSI predictions with
Sionna RT~\citep{hoydis2023sionna}.
The training and test sets contain
120 and 61
measurements, respectively.
Since the absolute transmit power and device offsets
are not independently calibrated, we evaluate RSSI
and estimate the power offset from training measurements only.

As shown in Fig.~\ref{fig:exp_real_pg}(c),
the adapted model reproduces the overall measured power
variation across the laboratory and corridor.
In comparison, RT predicts lower received power in
several laboratory regions
(Fig.~\ref{fig:exp_real_pg}(d)).
The model achieves a test MAE of
2.63\,dB,
compared with 9.18\,dB for RT.
This experiment evaluates scene-specific adaptation with
captured geometry; it does not constitute an evaluation
of the complete RGB-only pipeline.

\subsection{Ablation Studies}
\label{sec:exp_ablation}

We study TX conditioning, the PG readout, and directional
decoding on simulated validation scenes, using matched
training conditions within each comparison.

\paragraph{TX conditioning.}
Starting from identical initialization, we train two variants
for one PG epoch over the 230 training scenes, applying
TX conditioning either to surface tokens or only
to register tokens.
The remaining architecture is unchanged.
Surface-token conditioning reduces PG MAE from 2.406\,dB
to 2.055\,dB (Table~\ref{tab:ablation_pg}), supporting
direct incorporation of TX-relative surface information.

\paragraph{PG readout.}
With the same pretrained field frozen, we train readouts
with and without segment attention for one PG epoch.
Aggregating surface features along the TX--RX segment
reduces PG MAE from 1.905\,dB to 1.871\,dB.

\begin{table}[htbp]
    \centering
    \captionsetup{width=.66\linewidth}
    \small
    \setlength{\tabcolsep}{6pt}
    \caption{
    PG component studies with matched training within each group.
    The readout study uses a shared frozen pretrained field.
    }
    \label{tab:ablation_pg}
    \begin{tabular*}{.66\linewidth}{@{\extracolsep{\fill}}lc@{}}
        \toprule
        Variant & PG MAE (dB)$\downarrow$ \\
        \midrule
        \multicolumn{2}{@{}l}{\textit{TX conditioning}} \\
        \hspace{.8em}Register-token conditioning & 2.406 \\
        \hspace{.8em}Surface-token conditioning  & \textbf{2.055} \\
        \midrule
        \multicolumn{2}{@{}l}{\textit{PG readout}} \\
        \hspace{.8em}Without segment attention   & 1.905 \\
        \hspace{.8em}With segment attention      & \textbf{1.871} \\
        \bottomrule
    \end{tabular*}
\end{table}

\paragraph{Receiver-centered directional decoding.}
We evaluate the directional probe and TX-direction mixture
in a factorial comparison.
Without the probe, queries retain RX context and direction
encoding but omit sampled angle--distance surface features.
The mixture adds a component at the known TX direction.
All variants share a frozen pretrained PG field and train
their directional heads for 20 epochs.
Table~\ref{tab:ablation_pas} reports final-epoch SSIM
on 726 validation links, including 56 without a direct path.

The probe increases SSIM from 0.7327 to 0.7592
without the mixture.
The mixture provides the larger improvement, reaching
0.8668 alone and 0.8699 with the probe.
Two additional initialization seeds give probe gains
of 0.0050 and 0.0045 with the mixture enabled.
The complete decoder achieves the highest aggregate SSIM,
while component benefits vary across propagation conditions.

\begin{table}[htbp]
    \centering
    \captionsetup{width=.76\linewidth}
    \small
    \setlength{\tabcolsep}{5pt}
    \caption{
    Directional-decoder ablation with a shared frozen field
    and matched training.
    ``No direct'' denotes links without a direct path.
    }
    \label{tab:ablation_pas}
    \begin{tabular*}{.76\linewidth}{@{\extracolsep{\fill}}cccc@{}}
        \toprule
        Directional & TX-direction &
        \multicolumn{2}{c}{Spectrum SSIM$\uparrow$} \\
        \cmidrule(lr){3-4}
        probe & mixture & All & No direct \\
        \midrule
        --  & --  & 0.7327 & 0.5068 \\
        Yes & --  & 0.7592 & 0.4860 \\
        --  & Yes & 0.8668 & \textbf{0.5124} \\
        Yes & Yes & \textbf{0.8699} & 0.5045 \\
        \bottomrule
    \end{tabular*}
\end{table}

\subsection{Computational Efficiency}
\label{sec:exp_efficiency}

We benchmark spatial-spectrum prediction on an RTX 3090
across 46 validation scenes, using an earlier checkpoint
with the same architecture and tensor dimensions as the
final model.
Each scene uses one TX and either one or eight RXs.
Table~\ref{tab:runtime} averages per-scene median latencies
from three synchronized runs after one warm-up run.
For these timings, we use automatic mixed precision in the network.
Eligible operations use bfloat16 (BF16), a 16-bit floating-point format.
The array-response operator uses 32-bit floating-point (FP32) tensors.

Model timings include fresh TX-conditioned propagation,
RX decoding, array response, and CPU output transfer,
with scene encoding cached.
For timing, the standard Sionna path solver uses four million samples
per source, two seeds, and maximum path depth three, with line-of-sight,
specular, and diffuse propagation. We sum the propagation and spectrum-generation
times. The RT spectrum scores in Table~\ref{tab:exp_zero_shot} use additional
specular-path refinement.
Both exclude visual reconstruction and scene preparation.

\method{} takes 40.60\,ms for one RX and 42.41\,ms for eight,
compared with 218.56\,ms and 1266.01\,ms for RT.
The corresponding speedups of $5.38\times$ and $29.85\times$
demonstrate the benefit of sharing TX-conditioned computation
across RX queries under this RT configuration.

\begin{table}[htbp]
    \centering
    \captionsetup{width=.82\linewidth}
    \small
    \setlength{\tabcolsep}{5pt}
    \caption{
    Spatial-spectrum runtime on an RTX 3090, averaged over
    46 scene-level medians.
    Model timings include fresh TX propagation;
    RT timings sum separately measured stages.
    Speedups are ratios of mean runtimes.
    }
    \label{tab:runtime}
    \begin{tabular*}{.82\linewidth}{@{\extracolsep{\fill}}cccc@{}}
        \toprule
        RX queries & Standard Sionna RT (ms)
        & \method{} (ms) & Speedup \\
        \midrule
        1 & 218.56  & 40.60 & $5.38\times$ \\
        8 & 1266.01 & 42.41 & $29.85\times$ \\
        \bottomrule
    \end{tabular*}
\end{table}

\section{Conclusion}
\label{sec:conclusion}

We presented \method{}, a framework that transforms
calibrated multi-view RGB images into a reusable,
queryable radio field for unseen indoor environments.
Our central idea connects scene-wide propagation modeling
with receiver-centered directional decoding.
Hierarchical surface features and TX-conditioned token
interactions provide shared propagation context, while
RX-relative geometric support enables PG and normalized
PAS prediction.
Reusing the scene--TX representation across RX queries
supports efficient radio mapping without explicit
propagation-path tracing at inference.

Experiments on held-out simulated scenes demonstrate
zero-shot generalization from image-derived inputs,
with improved PG accuracy and spatial-spectrum similarity
over RT using reconstructed scene descriptions.
Scene-specific adaptation further incorporates available
RF observations, and experiments with real-world measurements
demonstrate the applicability of the pretrained radio model
beyond simulation.
These results support learning transferable propagation
from accessible visual observations when detailed physical
scene models are difficult to obtain.
Future work will extend the complete image-to-radio pipeline
to real environments and improve robustness to reconstruction
errors and simulation-to-real differences.

\section*{LLM Usage Statement}
OpenAI ChatGPT and Codex supported related-work preparation, manuscript drafting and editing, code implementation and debugging. OpenAI image-generation tools assisted in creating visual elements for the figures, which were subsequently edited and finalized by the authors. The authors take full responsibility for all submitted content.

\restoreparagraphpenalties
\setlength{\bibsep}{3pt plus 1pt minus 1pt}
\bibliographystyle{plainnat}
\bibliography{paper}

\clearpage
\renewcommand{\topfraction}{.88}
\renewcommand{\bottomfraction}{.80}
\renewcommand{\textfraction}{.08}
\renewcommand{\floatpagefraction}{.82}
\pdfbookmark[0]{Supplementary Material}{v2r.supplement}
{\LARGE\sffamily\bfseries Supplementary Material\par}
\smallskip

\setcounter{section}{0}
\setcounter{table}{0}
\setcounter{figure}{0}
\renewcommand{\thesection}{S\arabic{section}}
\renewcommand{\thetable}{S\arabic{table}}
\renewcommand{\thefigure}{S\arabic{figure}}
\renewcommand{\theHsection}{v2rsupp.\arabic{section}}
\renewcommand{\theHtable}{v2rsupp.\arabic{table}}
\renewcommand{\theHfigure}{v2rsupp.\arabic{figure}}
\newcommand{\VTwoSuppTopic}[1]{\par\smallskip\noindent\textbf{#1.}\enspace}

\section{Material assignments and visual inputs}
\label{v2rsupp:sec:materials}
Main-paper Fig.~1 illustrates the TX/RX query task. Main-paper Fig.~3 and the examples in Sect.~\ref{v2rsupp:sec:qual} show predictions at specific transmitters and receivers.

\VTwoSuppTopic{Reference material assignments} To generate the reference RF labels, we map each shape's optical material in LUMEN to a radio material in Sionna. Table~\ref{v2rsupp:tab:mats} lists every assignment observed across the 329 rooms. The table counts mesh shapes, so an object with several shapes can contribute several entries. The solver uses the assigned electrical properties for each class.

\begin{table}[htbp]
\centering
\captionsetup{width=.83\linewidth}
\caption{\textbf{Material assignments in the reference meshes at 3.5 GHz.} The last two columns give the scattering and cross-polarization discrimination coefficients supplied to Sionna. All thicknesses are 0.10 m. For the four custom classes, the text gives relative permittivity and conductivity.}
\label{v2rsupp:tab:mats}
\small
\setlength{\tabcolsep}{5.5pt}
\begin{tabular*}{.83\linewidth}{@{\extracolsep{\fill}}llrrr@{}}
\toprule
Optical identifier & RF material & Shapes & Scat. & XPD \\
\midrule
Plaster, shelves, unmatched IDs & ITU plasterboard & 28,040 & .3 & .3 \\
Metal & ITU metal & 5,051 & .0 & .0 \\
Wood & ITU wood & 4,517 & .3 & .3 \\
Glass & ITU glass & 1,922 & .1 & .2 \\
Marble & ITU marble & 224 & .2 & .3 \\
Plastic & Custom plastic & 1,922 & .2 & .5 \\
Fabric, rug & Custom cloth & 738 & .8 & .3 \\
Tile, vase & Custom pottery & 729 & .2 & .4 \\
Leather & Custom leather & 64 & .6 & .3 \\
\bottomrule
\end{tabular*}
\end{table}
Plasterboard covers 13,169 plaster references, 2,416 shelf references and 12,455 other references. The ITU classes use Sionna's frequency-dependent electrical properties. Custom $(\epsilon_r,\sigma\,[\mathrm{S/m}])$ values are $(2.3,0)$ for plastic, $(1.8,0)$ for cloth and leather, and $(9.0,0)$ for pottery. The material vocabulary includes rubber, although none of the 329 reference meshes contains a shape assigned to this class.

\VTwoSuppTopic{Material information available at prediction time} In main-paper Table~1, all four predictors start from the same 12 calibrated RGB views and their WorldMirror reconstruction. A fixed classifier supplies a 16-channel material posterior on a 4,096-point visual reconstruction. It was trained on training-scene geometry/material labels and 2.4/5-GHz RF supervision, with checkpoint selection by validation RF MAE. Its reference-frequency input when exporting these probabilities is 2.4 GHz. The main-paper simulated propagation predictor is trained at 3.5~GHz. For each of 16,384 reconstructed surface samples, we copy the nearest posterior $p$ and blend it with the uniform vector $u$ as $e^{-d/0.2}p+(1-e^{-d/0.2})u$, where $d$ is in meters. This reduces reliance on the classifier far from a support point. The channel vocabulary comprises concrete, brick, plasterboard, wood, glass, chipboard, plywood, marble, floorboard, metal, pottery, cloth, plastic, rubber, leather and a reserved channel. The network uses these class probabilities alongside position, normal, color, visual features, surface area and confidence. The predicted material classes carry no per-surface estimates of permittivity or conductivity. The RT adapter converts the estimated materials to hard assignments. Both adapters use only the image-derived material estimates at test time.

\section{Simulation targets, sampling, and evaluation}
\label{v2rsupp:sec:simulation}
\VTwoSuppTopic{Scene splits and target counts} Training, validation and test rooms are disjoint. At each of 256 TX positions per scene, the PG generator stores a $16\times32\times32$ grid spanning the floor footprint at 16 heights. A cell is geometrically valid when its center projects onto a floor triangle and lies outside the horizontal cross-sections of solid objects at that height. Walls, ceilings and exterior shells are excluded from the solid-interior test. Table~\ref{v2rsupp:tab:inventory} separates the two PAS sampling schemes that contribute to the 196,608 samples reported in the main paper.
\begin{table}[htbp]
\centering
\captionsetup{width=.88\linewidth}
\caption{\textbf{RF label inventory.} Counts in the two middle PAS columns precede the positive-reference mask. The last column counts eligible links from the fixed 16-link bank. The additional bank supplies the eight-room adaptation experiment. Together the two banks contain 196,608 links.}
\label{v2rsupp:tab:inventory}
\small
\setlength{\tabcolsep}{5.5pt}
\begin{tabular*}{.88\linewidth}{@{\extracolsep{\fill}}lrrrrr@{}}
\toprule
Split & Rooms & PG maps & Fixed PAS & Additional PAS & Eligible fixed \\
\midrule
Training & 230 & 58,880 & 3,680 & 87,504 & 3,623 \\
Validation & 46 & 11,776 & 736 & 103,840 & 726 \\
Test & 53 & 13,568 & 848 & 0 & 840 \\
\midrule
Total & 329 & 84,224 & 5,264 & 191,344 & 5,189 \\
\bottomrule
\end{tabular*}
\end{table}
The fixed bank uses TX indices 0 and 128 and eight RXs: the positions of cameras 0, 3, 6 and 9, and the midpoints of their four cyclic edges. The additional bank uses 32 TX slots sampled across the 256 positions and 128 distinct grid centers per room, with a full-sphere $180\times360$ power grid stored sparsely. Counts include completed batches in partially generated rooms. The Table~1 PAS evaluation and Table~4 decoder ablation use the fixed bank.

\VTwoSuppTopic{Path gain} Sionna's radio-map solver operates on the reference mesh at 3.5 GHz, with a single isotropic vertically polarized TX at 0 dBm. Line of sight, specular reflection and diffuse reflection are enabled to depth three. Refraction and diffraction are disabled. The receiver grid is a transparent measurement mesh. Two equal-area triangles form a rectangular cell; their powers are averaged, followed by a linear-power average across two independent replicas of two million samples per TX each (initial seeds 20261112 and 20365841). A nonfinite or negative replica is rerun in full. In the main comparison, each method is evaluated on the same preselected eight TXs per test room and 512 geometric-valid cells per TX. Zero reference gain is retained in the inventory and excluded from dB MAE.

\VTwoSuppTopic{Angular power and spatial spectra} For the fixed bank, the path solver collects powers of specular/direct paths and separately averages paths with a diffuse interaction over two diffuse replicas. The specular image-method implementation recomputes reflection geometry on the actual hit primitives for up to two additional passes, stopping when the primitive chain stabilizes. Paths sharing an ordered interaction/object/primitive sequence are resolved using the reflection-law residual. The solve uses four million samples per source and a 16-million-path cap. We add the squared coefficient magnitudes for vertical and horizontal RX polarizations into $90\times360$ world-frame bins (colatitude and azimuth). Reference gain is the sum of bin powers. Both gain and angular mass must be positive for SSIM.

For normalized bin powers $q_b$, world-frame bin-center directions $u_b$, array orientation $R$ (local to world), steering vector $a$, and unit-norm scan weights $w(v)$, the readout is
\[
 \begin{aligned}
 C &= \sum_b q_b\,a(R^\top u_b)a(R^\top u_b)^H,\\
 S(v) &= \mathcal N\!\left(w(v)^HCw(v)\right).
\end{aligned}
\]
The $4\times4$ planar array has half-wavelength spacing. We scan local elevations $1^\circ$--$90^\circ$ and azimuths $0^\circ$--$359^\circ$ using the first camera's full orientation. $\mathcal N$ subtracts the minimum and divides by the range with a $10^{-12}$ floor. For simulated spectra, SSIM uses a uniform $7\times7$ valid window, sample covariance and data range one. The observable is the array response to incoherently summed directional powers.

\section{Training, model selection, and visual coverage}
\label{v2rsupp:sec:training}
\VTwoSuppTopic{Observation and loss for PG} Let $c$ be a horizontal cell with center $r_c$ and full side vectors $a_1,a_2$. We query the four points $r_c+(s_1a_1+s_2a_2)/(2\sqrt{3})$, $s_1,s_2\in\{-1,1\}$. We convert predictions from dB to linear power, average, then return to dB. For a given TX, let $G_c$ be the reference cell gain and $\widehat G_c$ its prediction. The objective is
\[
 \begin{aligned}
 L_{\rm PG}={}&\mathop{\rm mean}_{G_c>0}|10\log_{10}\widehat G_c-10\log_{10}G_c|\\
 &+0.1\mathop{\rm mean}_{G_c=0}\log\!\left(1+100\widehat G_c/G_c^{\rm FS}\right).
\end{aligned}
\]
Here $G_c^{\rm FS}=(c_0/(4\pi f d_c))^2$, with $d_c=\max(\|r_c-t\|,0.05~\mathrm{m})$. An empty group contributes zero. Positive and zero cells are averaged separately.

\VTwoSuppTopic{Shared field} WorldMirror stays frozen. Initial shared-field training samples 512 geometry-valid cells without replacement per scene--TX draw and six draws per distributed PG update. Rooms are shuffled across sweeps, and TXs are cycled in permuted order. AdamW uses an initial schedule with peak learning rate $8\times10^{-5}$, weight decay .01, a 100-update warm-up and cosine decay. Once 460 cumulative scene--TX draws have been reached, every fourth PG update is followed by an angular update using at most two eligible point links per rank. This initial angular loss is intrinsic KL plus 0.1 times the point-PG absolute dB error. The next stage starts from the PG monitor checkpoint at step 9,600. Fresh AdamW at $2\times10^{-5}$ runs three complete PG-only epochs, each visiting 58,880 scene--TX groups and 802,398,720 geometric-valid cells. The retained shared field comes from epoch two.

\VTwoSuppTopic{PG readout} We copy the pretrained RX query and add a segment-attention branch with a zero-initialized output projection. The readout trains over one full PG epoch at $10^{-5}$ with the shared field frozen. A subsequent one-epoch comparison warm-starts the readout, using 512-cell microbatches and deterministic within-room greedy shortest-distance pairing of TXs. Each TX is used once per epoch. The selected variant adds two loss terms to $L_{\rm PG}$, each weighted by 0.1. They apply a 1-dB smooth-L1 penalty to the error in the predicted dB difference for (i) adjacent cells of the same TX, and (ii) the same cell under the paired TXs. Both reference gains must be positive. Grid-neighbor edges along $x,y,z$ are counted within each microbatch. No neighbor measurement is an inference input. The pooled PG MAE on the 46 validation rooms was lowest at update 6,144 of this stage.

\VTwoSuppTopic{PAS readout} The RX query and the shared field remain frozen. The probe projections, directional decoder and mixture gate receive fresh initialization. For eligible links the loss is $1-\mathrm{SSIM}(S,S^*)+\mathrm{MSE}(S,S^*)+0.01D_{\rm KL}(q^*\|q)$. The four Table~4 heads are compared after 20 epochs. The mixture training uses three scene--TX groups per effective update, AdamW at $10^{-4}$, weight decay .01, a 20-update warm-up and gradient clipping at 5. The probe-plus-mixture head at epoch 19 initializes the final continuation. That stage uses AdamW at $10^{-5}$, one room per update, both TXs and all eligible RXs. Link losses are averaged within active TXs and then across TXs. Among the continuation variants, validation SSIM selected the original spectrum objective without a neighboring-spectrum penalty at epoch 13. The final PG and PAS readouts use the same frozen field.

\VTwoSuppTopic{Effect of visual coverage} We freeze the final model and retain every other camera from the 12-view sequence in each of the 46 validation rooms. We recompute geometry, visual features and material probabilities from those six views. Both conditions use identical RF queries and the same camera orientation for the array readout.

\begin{table}[htbp]
\centering
\captionsetup{width=.82\linewidth}
\caption{\textbf{Sensitivity to the number of calibrated input views.} The last column gives the paired difference and its 95\% interval from 10,000 room-bootstrap replicates.}
\label{v2rsupp:tab:views}
\small
\setlength{\tabcolsep}{5.5pt}
\begin{tabular*}{.82\linewidth}{@{\extracolsep{\fill}}lrrr@{}}
\toprule
Metric & 6 views & 12 views & Change [95\% CI] \\
\midrule
PG (dB) & 2.099 & 1.989 & $-0.110$ [$-0.219$, $-0.021$] \\
SSIM & 0.8606 & 0.8708 & $+0.0102$ [$+0.0038$, $+0.0186$] \\
\bottomrule
\end{tabular*}
\end{table}

\section{Comparison and adaptation protocols}
\label{v2rsupp:sec:baseline-protocols}
Table~\ref{v2rsupp:tab:experiment-protocols} identifies the evaluation population, available RF observations and model used for each main-paper comparison.

\begin{table}[t]
\centering
\caption{\textbf{Protocols for main-paper Tables~1, 2 and 4.} In all three experiments, PG (when reported) is scored by MAE in dB and PAS by array-spectrum SSIM. In Table~2 the support budget includes both fitting and internal validation.}
\label{v2rsupp:tab:experiment-protocols}
\small
\setlength{\tabcolsep}{4pt}
\renewcommand{\arraystretch}{1.08}
\begin{tabular}{@{}p{.153\linewidth}p{.244\linewidth}p{.220\linewidth}p{.330\linewidth}@{}}
\toprule
\textbf{Experiment} & \textbf{Evaluation queries} & \textbf{RF support per target room} & \textbf{Model at evaluation} \\
\midrule
\raggedright Table~1\newline Cross-scene prediction &
\raggedright 53 test rooms. Cell PG on 213,139 positive cells and PAS on 840 eligible links. &
\raggedright 0. All methods use the same held-out queries. &
\raggedright Vision2Radio uses the final checkpoint selected on validation rooms. Sionna RT uses the photo-derived mesh described below. \tabularnewline
\addlinespace
\raggedright Table~2\newline Scene-specific adaptation &
\raggedright 8 validation rooms. Point PG and PAS on 256 links per room from 8 held-out TXs. &
\raggedright 32, 128 or 512 links from other TXs, with identical IDs across methods. The zero-shot row uses 0. &
\raggedright Vision2Radio fits residual adapters on a frozen network. Internal validation selects the fit. The zero-shot row uses the frozen predictor. \tabularnewline
\addlinespace
\raggedright Table~4\newline PAS decoder ablation &
\raggedright 46 validation rooms. PAS on 726 eligible links, including 56 without a direct path. &
\raggedright 0. The four heads train on the training rooms. &
\raggedright All four heads share the same frozen field and are evaluated at epoch~20. The RX probe and directional mixture vary independently. \tabularnewline
\bottomrule
\end{tabular}
\end{table}

\VTwoSuppTopic{Shared inputs in the zero-shot RT comparison} At 3.5~GHz, Vision2Radio and Sionna RT start from the same 12 calibrated RGB views, the same 16,384 WorldMirror surface samples in metric coordinates and the same estimated material probabilities at those samples (Sect.~\ref{v2rsupp:sec:materials}). They use identical TX coordinates, PG grid cells, PAS receiver positions and receiver-array orientations. We score both on the same reference cells and links with the same validity masks and spectrum normalization. Vision2Radio encodes the points with their soft material probabilities. RT constructs a Poisson mesh from the points and uses discrete materials derived from the most probable point labels. The original simulator mesh and its assigned materials supply the reference targets.

\VTwoSuppTopic{Sionna RT mesh and solver} Poisson reconstruction uses depth eight, trims the bottom 2\% by density and applies 0.05-m bounding-box padding. A triangle is retained only if its vertices and centroid lie within $\max(0.15~\mathrm{m},3d_{\rm NN})$ of the input points, where $d_{\rm NN}$ is the median nearest-neighbor spacing. The PG solver and PAS path-to-bin settings follow Sect.~\ref{v2rsupp:sec:simulation} on this reconstructed mesh. RT zero-power predictions on eligible reference links remain in the evaluation.

Point2Radio uses photo-derived positions, normals and hard estimated materials encoded as 3.5-GHz material features. Its native PG model starts from scratch and trains over three complete passes of the geometry-valid training population (Adam, base learning rate $2\times10^{-4}$). Its PAS result (0.6353 SSIM in main-paper Table~1) uses the authors' Fourier direction head fitted to the normalized $90\times360$ array spectra. We freeze the other parameters, keep batch normalization in evaluation mode and train the head with Adam at $5\times10^{-5}$ for 20,000 updates, four RXs per update. The native spectral loss uses peak, SSIM and auxiliary weights of 4, .25 and .1. The validation SSIM selects the reported head.

Wi-GATr converts photo geometry into 512 groups with farthest-point sampling and distance/normal grouping, and represents them as tangent triangles with material attributes. The native 32-block PG model starts from its earlier step-9,200 checkpoint and continues for 6,000 updates at $10^{-4}$. Each update draws two TXs and 32 valid RX cells per TX. Its objective uses positive-gain dB MSE and a zero-gain penalty of weight 0.1. Both learned baselines average linear power over four points per cell. Wi-GATr predicts scalar PG only.

\VTwoSuppTopic{Scene-specific adaptation in main-paper Table 2} Each of the eight validation rooms uses 32 TX slots and 128 candidate RX positions from the additional PAS bank. A seeded permutation reserves eight TXs for testing. We draw 32 positive-gain links per reserved TX, yielding 256 fixed test links per scene. From the other 24 TXs we shuffle positive links and take nested support prefixes. Budgets of 32, 128 and 512 allocate respectively 26/6, 102/26 and 410/102 links to fitting/internal validation. Every method receives identical IDs. Model selection checks the internal validation split every 200 updates within a 2,000-update budget. Table~2 averages the eight room means equally. Here PG is point gain at the RX, whereas Table~1 evaluates cell averages.

Vision2Radio freezes its pretrained network. A residual adapter combines the cached readout features with RX/TX coordinates, displacement and distance, standardized from fitting links. The PG adapter has a 128-unit hidden layer and adds a scalar dB residual. The PAS adapter has a 128-unit projection and a 2D spectral head, and adds a residual to the base spectrum before clipping to $[0,1]$. AdamW decays from $10^{-3}$ to $10^{-5}$ with weight decay $10^{-4}$. The respective minibatches are at most 64 PG or four PAS links. PG minimizes L1 and PAS minimizes $1-\mathrm{SSIM}+\mathrm{MSE}$. The unadapted predictor is eligible at step zero.

NeRF2 fits each scene from scratch using 64 samples per ray. Adam uses weight decay $5\times10^{-5}$ and a cosine schedule from $8\times10^{-4}$ to $10^{-6}$. Its PG renderer uses 324 directions, 3.5-GHz phase and a support-derived dB scale; the PAS fit samples 4,096 angular pixels per update. WRF-GS+ and GAI-GS initialize 16,384 Gaussians at the reconstructed surface points. Both use native densification every 100 updates after update 500. Their angular predictions are resampled onto the common array-local hemisphere. The Gaussian fits use one spectrum per update and a loss of $0.8L_1+0.2(1-\mathrm{SSIM})$, with an additional $0.01$-weighted attenuation penalty for GAI-GS. The common update cap leaves method-specific differences in computational cost and convergence.

\VTwoSuppTopic{Runtime in main-paper Table 5} We timed an earlier checkpoint of the same architecture on an RTX 3090. Each room had one warm-up run and three synchronized repetitions. With automatic mixed precision, eligible network operations used BF16. The array readout used FP32 tensors. The reported neural time includes fresh TX transport, RX queries, array readout and transfer of the output to CPU; the scene encoding is cached. The timing benchmark uses Sionna's standard path solver and combines separately timed solve/binning and array-readout stages. The Table~1 spectrum accuracy experiment additionally refines specular paths. We average the per-room medians over 46 matched rooms. For one and eight RXs, respectively, the resulting times are 40.60 and 42.41~ms for Vision2Radio and 218.56 and 1,266.01~ms for RT. Table~5 divides the RT mean by the model mean. Both timings exclude reconstruction and scene preparation.

\section{Data split and calibration for measured RFID spectra}
\label{v2rsupp:sec:rfid}
\VTwoSuppTopic{Measured spectra and split} The public NeRF2 RFID s23 split contains 4,898 training tags and 1,225 test tags. Each tag has one $90\times360$ spectrum from a fixed $4\times4$ receiver array. We scale the 8-bit spectra to $[0,1]$ and use the nominal carrier of 915~MHz. Tag and receiver coordinates are expressed in the measurement frame.

\VTwoSuppTopic{Fixed-epoch adaptation of Vision2Radio} For the Table~1 backbone, we align the point cloud using the room transform from the original scene processing. In column-vector notation this is $p_{\rm RF}=R_z(-48^\circ)p+t$, with $t=(-2.185,-4.284,0.400)^\top$~m. This alignment uses no measured spectra and has no independent survey anchors. We sample 16,384 points from the 211,471 points in the room crop. A feature predictor trained on simulated geometry supplies the visual descriptors. We use the training-set mean color and a uniform material prior.

We froze the Vision2Radio backbone and fitted a position-conditioned residual on the 4,898 training tags for 200 epochs. We fixed this schedule after earlier experiments had used the public test split. At the final epoch, the 1,225 test tags give mean SSIM 0.8742 and median 0.9056 with an $11\times11$ Gaussian window (TorchMetrics, $\sigma=1.5$, data range one). With a uniform $7\!\times\!7$ window, the same predictions give mean 0.8488 and median 0.8853. The baseline curves are separately archived distributions. Tag correspondence across all four methods has not been verified.

\section{Measured received power and calibration}
\label{v2rsupp:sec:rssi}
\VTwoSuppTopic{Equipment and acquisition} A Huawei Mate~60~Pro served as the Wi-Fi hotspot in a laboratory adjoining a corridor. We scanned the room with an 11-inch Apple iPad Pro (4th generation) and carried the same iPad along the route while NetLens recorded received signal strength (RSSI). The hotspot stayed on a corner desk during the first walk and at a more central position during the second. Each NetLens record pairs RSSI in dBm with elapsed time and the receiver's local $(X,Y,Z)$ position in meters. Both walks recorded the same access point on channel~153 at 5.765~GHz, with a median interval of 1.50~s between records in each walk. The desk walk supplied the 303 records used for main-paper Fig.~5. The second walk supplied 94 records for the relocation experiment (Sect.~\ref{v2rsupp:sec:relocation}).

\VTwoSuppTopic{Trajectory split} For Fig.~5, the first 61 indices of a NumPy PCG64 permutation of the 303 records (seed 20261117) form the test set. We sort the remainder and shuffle with a fresh generator at the same seed, taking 120 for fitting and leaving 122 unused. The median distance from a test position to the nearest fitting position is 0.240 m. Four test records share a stored position with a fitting record. We selected the 120-record budget after comparing budgets on these 61 test records.

\VTwoSuppTopic{Readout fitting} The captured mesh supplies 16,384 area-sampled points, normals and colors, with zero visual embeddings, unit confidence and uniform material probabilities. The Fig.~5 computation uses TX and RX positions in the original capture frame. The floor-plan visualization then applies the trajectory registration. We use the capture origin as TX and add $20\log_{10}(3.5/5.765)$ dB to the 3.5-GHz field prediction. Adam fits the PG readout and an additive bias for 300 updates of 32 records, with a 20-step warm-up, peak rate $10^{-4}$ and cosine decay. We use a 2-dB Huber loss plus $10^{-3}$ times the squared parameter displacement from the initial readout.

\VTwoSuppTopic{RT and power calibration} RT uses the captured mesh, ITU plasterboard (0.10-m thickness, scattering and XPD both 0.3), a vertically polarized isotropic TX and dual-polarization reception. A single depth-three solve uses 200,000 samples per source and a 400,000-path cap with direct, specular, diffuse and refracted paths enabled. The RT prediction is $s=10\log_{10}\max(G,10^{-15})$. Both methods use the same captured mesh, TX/RX records and fitting/test IDs. The neural model fits its PG readout; RT keeps the propagation parameters above fixed. For each method, we calibrate $s+b$ using the median fitting-set residual $b=\mathrm{median}_i(y_i-s_i)$. After neural readout fitting, we recompute the offset from the lower middle residual. RT averages the two middle residuals, giving $+9.899$~dB. On the 61 test records the mean absolute errors are 2.6267 dB for the adapted model and 9.1826 dB for RT.

\begin{figure}[!htbp]
\centering
\includegraphics[width=\linewidth]{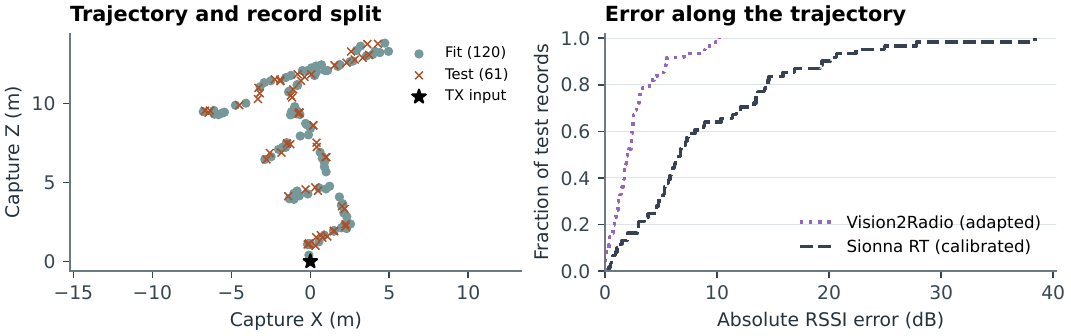}
\caption{\textbf{Within-trajectory RSSI evaluation.} Left, fitting and test locations in capture coordinates. Right, cumulative absolute error on the 61 test records.}
\label{v2rsupp:fig:meas}
\end{figure}

\subsection{Frozen inference after moving the transmitter}
\label{v2rsupp:sec:relocation}
In a separate fit, we register both the desk transmitter and the receiver trajectory to the room mesh before inference. We retain the 61 Fig.~5 test records. We fit the readout on 120 first-walk records, excluding records in the same 0.5-m horizontal cells as the test records and records within 5~cm of the transmitter reference. This registered fit yields 2.64~dB MAE at the desk. We freeze its weights and power offset for the second walk.

Each NetLens walk has its own local coordinate frame. We align the horizontal receiver trajectories using positions and acquisition order. The median distance between matched positions is 0.18~m. To locate the new transmitter, we use the strongest RSSI among 30 records within 2~m of the approximate placement on the floor plan. The peak is $-31$~dBm at mesh $(X,Z)=(1.18,-0.43)$~m. We retain the desk antenna height. This procedure uses second-walk RSSI for localization. The 64 records outside the search region supply the evaluation measurements.

\begin{table}[htbp]
\centering
\captionsetup{width=.70\linewidth}
\caption{\textbf{Transfer to the second transmitter position.} Mean absolute RSSI error on the same 64 records outside the localization region. Each row uses power calibration from the desk walk.}
\label{v2rsupp:tab:relocation}
\small
\setlength{\tabcolsep}{5pt}
\begin{tabular*}{.70\linewidth}{@{\extracolsep{\fill}}llr@{}}
\toprule
Readout & TX coordinate & MAE (dB)\\
\midrule
Desk-adapted & Original desk & 6.91\\
Desk-adapted & Local RSSI peak & 5.35\\
Pretrained & Local RSSI peak & 4.97\\
\bottomrule
\end{tabular*}
\end{table}

Updating only the TX coordinate reduces MAE by 1.57~dB for the frozen desk-adapted readout (computed before rounding). The pretrained readout with desk-only power calibration gives the lowest MAE on this walk. This experiment evaluates one transmitter move, with an RSSI-derived position and a shared antenna-height assumption.

\begin{figure}[!htbp]
\centering
\includegraphics[width=\linewidth]{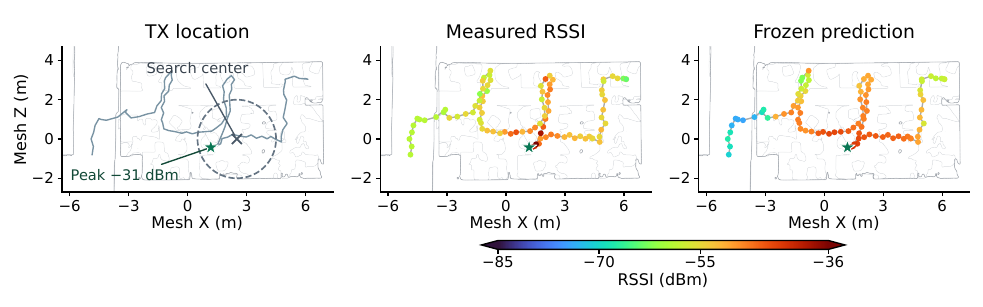}
\caption{\textbf{Transmitter relocation in the measured room.} The dashed circle marks the search region and the star marks its peak-RSSI location. The middle and right panels show all 94 records along the second walk on the Fig.~5 color scale. Table~\ref{v2rsupp:tab:relocation} scores the 64 records outside the circle.}
\label{v2rsupp:fig:relocation}
\end{figure}

\section{Paired comparisons across unseen scenes}
\label{v2rsupp:sec:v2r-supp-paired}
Main-paper Table~1 pools predictions across 53 held-out scenes. On the common photo-derived inputs, the pooled PG MAEs are 1.597~dB for Vision2Radio and 2.735~dB for Sionna RT; their pooled spectrum SSIMs are 0.8831 and 0.8531. In Table~\ref{v2rsupp:tab:v2r-scene-differences}, each room contributes one paired difference, regardless of its number of eligible queries. For path gain (PG), we match predictions by scene, transmitter, and receiver-cell index across all four methods. The evaluation contains eight transmitters and 512 sampled cells per transmitter in each scene. Of the 217,088 cells, 213,139 have positive reference gain and enter the dB MAE. For the power angular spectrum (PAS), we match scene, transmitter, and receiver indices. Of 848 queries, 840 have positive reference gain and positive angular mass and enter the spatial-spectrum SSIM.

\begin{table}[htbp]
\centering
\captionsetup{width=.96\linewidth}
\caption{\textbf{Scene-level paired improvements on the test split.} A positive value favors Vision2Radio. Each scene contributes one mean error or similarity score per method. Wins count scenes with a strictly positive difference. The interval estimates uncertainty in the mean paired difference across scenes.}
\label{v2rsupp:tab:v2r-scene-differences}
\small
\setlength{\tabcolsep}{5pt}
\begin{tabular*}{.96\linewidth}{@{\extracolsep{\fill}}llrrrr@{}}
\toprule
Metric & Comparator & Wins / 53 & Mean & Median & 95\% CI for mean \\
\midrule
PG MAE reduction (dB) & Sionna RT    & 44 & 1.139 & 0.468 & [0.621, 1.769] \\
                       & Wi-GATr      & 46 & 0.217 & 0.181 & [0.154, 0.284] \\
                       & Point2Radio  & 53 & 1.098 & 0.938 & [0.964, 1.238] \\
\addlinespace
Spectrum SSIM increase & Sionna RT    & 44 & 0.0303 & 0.0213 & [0.0171, 0.0472] \\
\bottomrule
\end{tabular*}
\end{table}

\begin{figure}[!htbp]
\centering
\includegraphics[width=\linewidth]{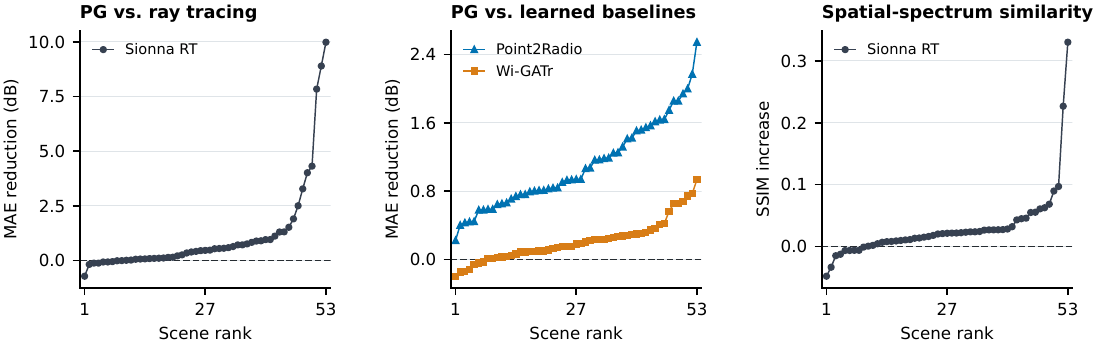}
\caption{\textbf{Distribution of the paired differences.} Each curve contains all 53 test scenes, ranked independently for its comparator. Values below zero favor the comparator. The two PG panels use different vertical scales to preserve the spread of each comparison.}
\label{v2rsupp:fig:v2r-scene-differences}
\end{figure}

Every test room has lower PG MAE with Vision2Radio than with Point2Radio. Against RT, the mean PG reduction (1.139~dB) exceeds the median (0.468~dB), indicating larger gains in a subset of rooms. The median reduction against Wi-GATr is 0.181~dB. Vision2Radio also attains higher mean spectrum SSIM than Sionna RT in 44 of the 53 rooms.

\begin{figure}[!htbp]
\centering
\includegraphics[width=\linewidth]{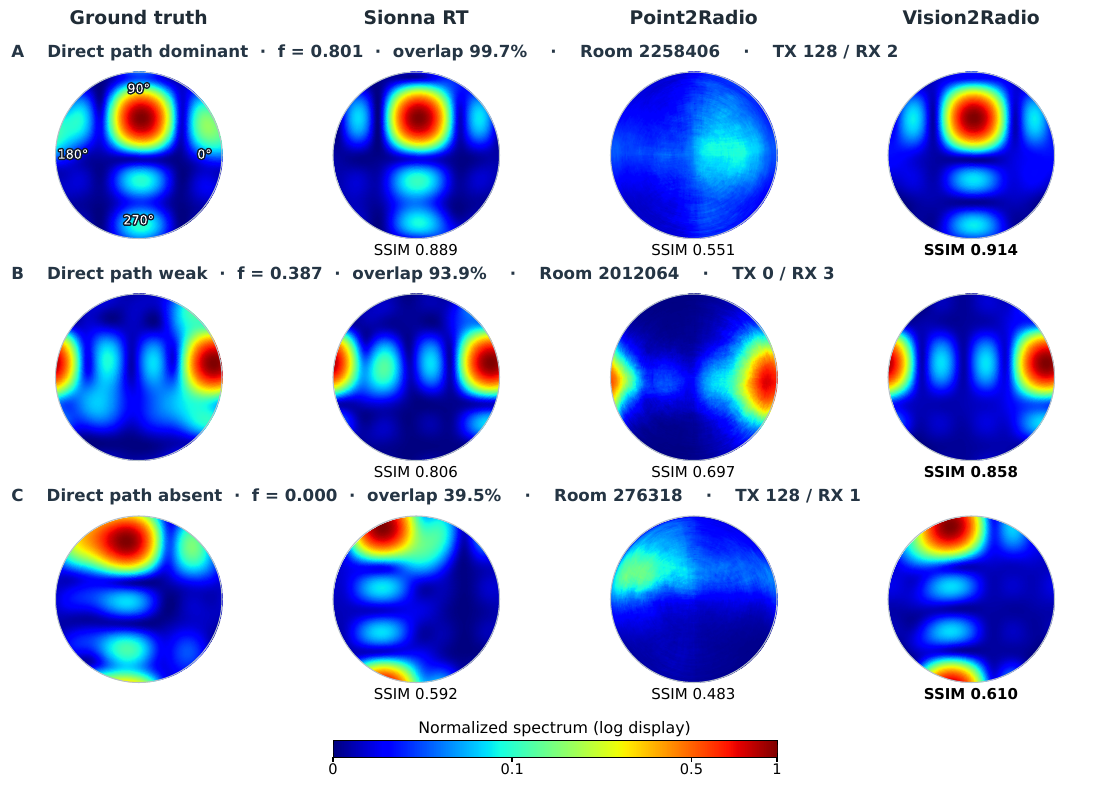}
\caption{\textbf{Zero-shot polar spectra on matched receiver queries.} The rows illustrate a central lobe with a dominant direct path, two rim lobes with a weak direct path, and an off-axis lobe with no direct path. We selected examples from distinct rooms to illustrate different lobe shapes, favoring agreement between the predicted and reference half-peak regions. Each displayed link has a Vision2Radio SSIM more than 0.01 above RT and higher than Point2Radio. Overlap is the intersection area divided by the union area on the projected disk. The no-direct example retains appreciable lobe error. Table~\ref{v2rsupp:tab:v2r-test-path} covers all 840 links. Azimuth increases counterclockwise from the right, and radius is $\cos(\mathrm{elevation})$. All panels use the Fig.~3 display mapping $\log(1+30u)/\log(31)$; SSIM uses the linear spectra. RT uses the same photo-derived scene.}
\label{v2rsupp:fig:v2r-path-examples}
\end{figure}

\VTwoSuppTopic{Aggregation and uncertainty} Main-paper Table~1 pools eligible cells or links. Here each room receives equal weight. We form 95\% percentile intervals from 50,000 paired bootstrap draws, resampling whole rooms with replacement and retaining all predictions for each selected room. Positive-reference cells whose RT prediction is zero enter the PG MAE at the evaluation floor of $-150$~dB. Only the pooled test SSIM is available for the Point2Radio Fourier head. For Fig.~\ref{v2rsupp:fig:v2r-path-examples}, we rerun the frozen head on up to 12 shortlisted links per stratum.

\VTwoSuppTopic{Transfer from a frozen 3.5-GHz predictor} We evaluate the Table~1 checkpoint at the same TX and RX positions in all 53 test rooms. Sionna recomputes the reference at each target carrier using the original scene mesh and the propagation settings of Sect.~\ref{v2rsupp:sec:simulation}. The material estimator had RF supervision at 2.4 and 5.0~GHz in the training rooms. Its photo-derived probabilities stay fixed here. Target-band RF labels from the test rooms enter only the scoring.

For PG, analytic scaling adds $20\log_{10}(3.5\,\mathrm{GHz}/f)$ to every predicted cell gain in dB. It preserves the spatial pattern and shifts its overall level. Table~\ref{v2rsupp:tab:frequency-transfer} compares this rule with reusing the same map unchanged, passing $f$ directly to the network, and a free-space reference. For the latter, we average $(c_0/(4\pi f d))^2$ over the same four within-cell points in linear units, using TX--point distance $d$ with a 3-cm floor. The scaled map has the lowest MAE at both target carriers. Even when applied to the 3.5-GHz ground truth, the same shift leaves mean absolute errors of 0.859 and 0.515~dB at 2.4 and 5.0~GHz.

For PAS, the network predicts once at 3.5~GHz. We score that same normalized spectrum at each band using a $4\times4$ array with half-wavelength spacing at that carrier. The physical spacing therefore varies with frequency. The simulated 3.5-GHz reference itself has SSIM 0.9429 with the 2.4-GHz reference and 0.9723 with the 5.0-GHz reference. The prediction scores therefore describe reuse of a normalized angular pattern across bands with similar reference spectra.

\begin{table}[htbp]
\centering
\captionsetup{width=.76\linewidth}
\caption{\textbf{Carrier-frequency transfer with frozen weights.} Columns give the target frequency in GHz. PG MAE uses the same 213,139 positive cells and spectrum SSIM uses the same 840 links in each column. Reference-to-reference SSIM uses simulated spectra at both frequencies.}
\label{v2rsupp:tab:frequency-transfer}
\small
\setlength{\tabcolsep}{5pt}
\begin{tabular*}{.76\linewidth}{@{\extracolsep{\fill}}lrrr@{}}
\toprule
Target frequency (GHz) & 2.4 & 3.5 & 5.0 \\
\midrule
\multicolumn{4}{@{}l}{\textit{PG MAE (dB) $\downarrow$}} \\
Free-space gain at $f$ & 3.258 & 2.977 & 3.078 \\
Unchanged 3.5-GHz map & 4.463 & 1.597 & 3.686 \\
Direct $f$ input & 4.636 & 1.597 & 3.801 \\
Analytically scaled map & 1.805 & 1.597 & 1.681 \\
\addlinespace
\multicolumn{4}{@{}l}{\textit{Normalized spectrum SSIM $\uparrow$}} \\
Reused 3.5-GHz prediction & 0.8483 & 0.8831 & 0.8758 \\
3.5-GHz vs.\ target reference & 0.9429 & 1.0000 & 0.9723 \\
\bottomrule
\end{tabular*}
\end{table}

\section{Spectrum accuracy by direct-path strength}
\label{v2rsupp:sec:direct-path-strength}
We group the 840 eligible test links by the fraction of reference power carried by the direct path, $f=G_{\rm direct}/G_{\rm total}$. For each link, Vision2Radio and Sionna RT use the same photo-derived scene information, TX and RX positions, and array orientation (Sect.~\ref{v2rsupp:sec:baseline-protocols}). We score both predictions against the same reference spectrum using the Table~1 SSIM protocol.

\begin{table}[htbp]
\centering
\captionsetup{width=.97\linewidth}
\caption{\textbf{Zero-shot spatial-spectrum SSIM by direct-path power.} Means weight each eligible link equally. The paired difference is Vision2Radio minus Sionna RT, computed before rounding. The 95\% intervals resample rooms within each row. A room may contribute links to several strata.}
\label{v2rsupp:tab:v2r-test-path}
\small
\setlength{\tabcolsep}{5pt}
\begin{tabular*}{.97\linewidth}{@{\extracolsep{\fill}}lrrrrrr@{}}
\toprule
Direct path & Links & Rooms & Sionna RT & Vision2Radio & Difference & 95\% CI \\
\midrule
All & 840 & 53 & 0.8531 & 0.8831 & $+0.0301$ & $[0.0168, 0.0471]$ \\
Dominant ($f>0.5$) & 731 & 53 & 0.8828 & 0.9162 & $+0.0334$ & $[0.0187, 0.0522]$ \\
Weak ($0<f\leq0.5$) & 71 & 26 & 0.7540 & 0.7642 & $+0.0102$ & $[-0.0106, 0.0303]$ \\
Absent ($f=0$) & 38 & 16 & 0.4658 & 0.4692 & $+0.0035$ & $[-0.0520, 0.0532]$ \\
\bottomrule
\end{tabular*}
\end{table}

The direct path carries more than half the received power on 731 of 840 links. This group has the largest mean SSIM difference between Vision2Radio and Sionna RT ($+0.0334$). Both methods score lower as the direct-path fraction decreases. The 38 links without a direct path span 16 rooms. Their mean SSIMs are 0.4692 for Vision2Radio and 0.4658 for RT, and the paired interval includes zero.

\section{Input attributes and decoder initialization}
\label{v2rsupp:sec:verified-ablations}

\VTwoSuppTopic{Reconstructed point attributes} We repeat the one-epoch surface-token PG training protocol of main-paper Table~3. The full-input condition is the surface-token row of main-paper Table~3 (2.055~dB). The register-token comparison there gives 2.406~dB. All three input ablations use the same initialization, training population and optimizer schedule. Before pooling the reconstructed points, we either retain all inputs, replace each 16-class material posterior with a uniform distribution, or set each explicitly supplied surface normal to zero. Point positions, RGB and visual features are available in every condition. Each resulting PG model supplies a frozen field for a 20-epoch PAS head fit with the same input treatment. Table~\ref{v2rsupp:tab:attributes} uses the final PAS epoch for every row.

\begin{table}[htbp]
\centering
\captionsetup{width=.76\linewidth}
\caption{\textbf{Matched input ablations on 46 validation rooms.} PG measures cell-level path-gain error. Spectrum SSIM averages over 726 eligible receiver links.}
\label{v2rsupp:tab:attributes}
\small
\setlength{\tabcolsep}{5.5pt}
\begin{tabular*}{.76\linewidth}{@{\extracolsep{\fill}}lrr@{}}
\toprule
Point attributes & PG MAE (dB) $\downarrow$ & SSIM $\uparrow$ \\
\midrule
All inputs & 2.055 & 0.8671 \\
Uniform material posterior & 2.029 & 0.8673 \\
Surface normals set to zero & 2.334 & 0.8639 \\
\bottomrule
\end{tabular*}
\end{table}

Removing the explicit normals raises PG MAE by 0.279~dB and reduces SSIM by 0.0032. Using a uniform material posterior gives comparable scores at this training budget. Geometry and appearance can still convey information about materials and orientation in both controls. Table~\ref{v2rsupp:tab:views} varies visual coverage before reconstruction. The full-input SSIM of 0.8671 belongs to this one-epoch PG field and its new PAS head. The separate PG readout study in main-paper Table~3 compares checkpoints selected at update 24,576 under the same frozen field. Exhaustive validation gives 1.905~dB without segment attention and 1.871~dB with it.

\VTwoSuppTopic{Directional probe across initializations} With the TX-direction mixture enabled, we train paired heads with and without the probe on the same frozen field. We evaluate each pair after 20 epochs on identical links. For each initialization, we resample whole rooms with replacement 50,000 times and recompute the link-weighted mean difference.

\begin{table}[htbp]
\centering
\captionsetup{width=.82\linewidth}
\caption{\textbf{SSIM change from adding the directional probe.} Brackets give 95\% percentile intervals over rooms for each initialization. The no-direct subset contains 56 links in 24 rooms.}
\label{v2rsupp:tab:probe-seeds}
\small
\setlength{\tabcolsep}{5.5pt}
\begin{tabular*}{.82\linewidth}{@{\extracolsep{\fill}}lrr@{}}
\toprule
Initialization & All 726 links & No direct path \\
\midrule
Table~4 & $+0.0031$ [$-0.0008$, $+0.0071$] & $-0.0079$ [$-0.0346$, $+0.0233$] \\
\addlinespace Repeat 1 & $+0.0050$ [$+0.0015$, $+0.0087$] & $+0.0033$ [$-0.0222$, $+0.0336$] \\
\addlinespace Repeat 2 & $+0.0045$ [$+0.0010$, $+0.0081$] & $+0.0018$ [$-0.0226$, $+0.0314$] \\
\bottomrule
\end{tabular*}
\end{table}

The probe increases aggregate SSIM for all three initializations. On links without a direct path, its incremental effect changes sign and all three intervals include zero. The same original epoch-20 heads score 0.8770 (without probe) and 0.8824 (with probe) on the 840 test links. Across three initializations the corresponding test means are 0.8773 and 0.8829, a paired gain of 0.0056 (95\% room-bootstrap interval [0.0032, 0.0079]). Main-paper Table~4 reports the original initialization on 726 validation links (0.8668 and 0.8699). Table~1 uses the later, validation-selected checkpoint on the test links (0.8831).

\section{Spatial holdout and transmitter-direction sensitivity}
\label{v2rsupp:sec:spatial-holdout}
\VTwoSuppTopic{Received power in held-out regions} We partition the 303 RSSI records from the walk in Fig.~5 into five contiguous bands along the first principal axis of the horizontal receiver coordinates. Each band serves once as the test region. For each fold we draw 120 fitting records from other bands, excluding any record within 1~m horizontally of any test location. Only receiver coordinates determine the folds and exclusion buffer. We restart adaptation from the simulation checkpoint for each fold and retain the 300-update schedule of Sect.~\ref{v2rsupp:sec:rssi}. Each method estimates its offset on the same fitting records. For comparison, the original within-trajectory fit in Fig.~5 yields 2.63~dB on 61 test records. Repeating that fit with the same 120 training records yields 2.58~dB. Calibrated RT gives 9.18~dB on the same test records.

\begin{table}[htbp]
\centering
\captionsetup{width=.84\linewidth}
\caption{\textbf{Buffered spatial holdout on the measured trajectory.} The gap is the smallest horizontal distance from a test record to a fitting record. Each measurement appears exactly once in the pooled test result. Both error columns report RSSI MAE in dB.}
\small
\setlength{\tabcolsep}{5.5pt}
\begin{tabular*}{.84\linewidth}{@{\extracolsep{\fill}}lrrrr@{}}
\toprule
Band & Records & Gap (m) & Adapted Vision2Radio & Calibrated RT \\
\midrule
1 & 61 & 1.07 & 3.99 & 9.13 \\
2 & 61 & 1.10 & 4.28 & 13.07 \\
3 & 61 & 1.02 & 11.56 & 7.90 \\
4 & 60 & 1.04 & 11.48 & 15.12 \\
5 & 60 & 1.01 & 6.92 & 9.77 \\
\midrule
Pooled & 303 &  & 7.64 & 10.99 \\
\bottomrule
\end{tabular*}
\end{table}

With the same captured mesh, spatial folds and fitting records for both methods, the adapted readout reduces MAE by 3.35~dB relative to calibrated RT. The readout has lower MAE in four of the five regions. All five regions lie along the same walk with a fixed transmitter.

\VTwoSuppTopic{Sensitivity of the explicit TX-direction term} We freeze the Table~1 checkpoint and rotate only the geometric direction used to place its gated angular mass around the world vertical. The transmitter-conditioned field, receiver query, learned angular distribution, mixture weight, and array orientation stay fixed for every link. At each nonzero angle we average the SSIM from the positive and negative rotations for each link. This intervention measures sensitivity to the direction supplied to the explicit mixture component. Actual errors in transmitter location could also change the learned field.

\begin{table}[htbp]
\centering
\captionsetup{width=.82\linewidth}
\caption{\textbf{Validation spatial-spectrum SSIM under azimuth perturbations.} All conditions use identical links. The reference direct-power fraction $f$ defines the strata.}
\small
\setlength{\tabcolsep}{5.5pt}
\begin{tabular*}{.82\linewidth}{@{\extracolsep{\fill}}lrrrr@{}}
\toprule
Direct path & Links & Exact & $\pm 15^\circ$ & $\pm 30^\circ$ \\
\midrule
All & 726 & 0.8708 & 0.7108 & 0.6115 \\
Dominant ($f>0.5$) & 612 & 0.9127 & 0.7318 & 0.6224 \\
Weak ($0<f\leq0.5$) & 58 & 0.7820 & 0.6945 & 0.6201 \\
Absent ($f=0$) & 56 & 0.5050 & 0.4977 & 0.4835 \\
\bottomrule
\end{tabular*}
\end{table}

The $30^\circ$ perturbation changes mean SSIM by $-0.2903$ on direct-dominant links and by $-0.0216$ on links without a direct path (perturbed minus exact).

\section{Visual point features at fixed geometry}
\label{v2rsupp:sec:point-feature-control}
To isolate the contribution of WorldMirror's learned point features, we replace each feature vector with zeros before surface encoding in every training and validation room. The point positions, explicit normals, RGB, surface areas, confidence scores and material posteriors are identical across conditions.

We use the full-input run from Sect.~\ref{v2rsupp:sec:verified-ablations} as the reference. The masked PG model starts from the same initialization and trains for one complete epoch with three distributed ranks, the same ordering of scene--transmitter pairs and the same optimizer schedule. Each field then remains frozen while a fresh PAS head trains for 20 epochs with the same initialization and query order. We compare the final epochs on the 46 validation rooms.

\begin{table}[htbp]
\centering
\captionsetup{width=.84\linewidth}
\caption{\textbf{Effect of removing the WorldMirror point features.} The change is the zero-feature value minus the full-input value. A positive PG change or a negative SSIM change favors the full input.}
\small
\setlength{\tabcolsep}{5.5pt}
\begin{tabular*}{.84\linewidth}{@{\extracolsep{\fill}}lrrrr@{}}
\toprule
Metric & Full & Masked & Change & 95\% CI \\
\midrule
PG (dB) & 2.055 & 2.167 & $+0.112$ & [$+0.066$, $+0.167$] \\
SSIM & 0.8671 & 0.8690 & $+0.0019$ & [$-0.0013$, $+0.0061$] \\
\bottomrule
\end{tabular*}
\end{table}

PG MAE pools positive reference cells from the exhaustive validation grid. Spatial-spectrum SSIM averages over 726 eligible links. For each metric, we draw 50,000 paired room-bootstrap replicates, retaining every eligible cell or link in each selected room and recomputing the pooled difference. These intervals quantify variation across rooms conditional on this training initialization.

Masking the descriptors raises PG MAE by 0.112~dB. The SSIM difference is small and its interval includes zero. Changing the number of views in Table~\ref{v2rsupp:tab:views} also changes the geometry and the other reconstructed attributes.

\clearpage
\setlength{\intextsep}{7pt plus 1pt minus 1pt}
\section{Qualitative comparisons with the main-paper baselines}
\label{v2rsupp:sec:qual}
\begin{figure}[H]
\centering
\includegraphics[width=.95\linewidth]{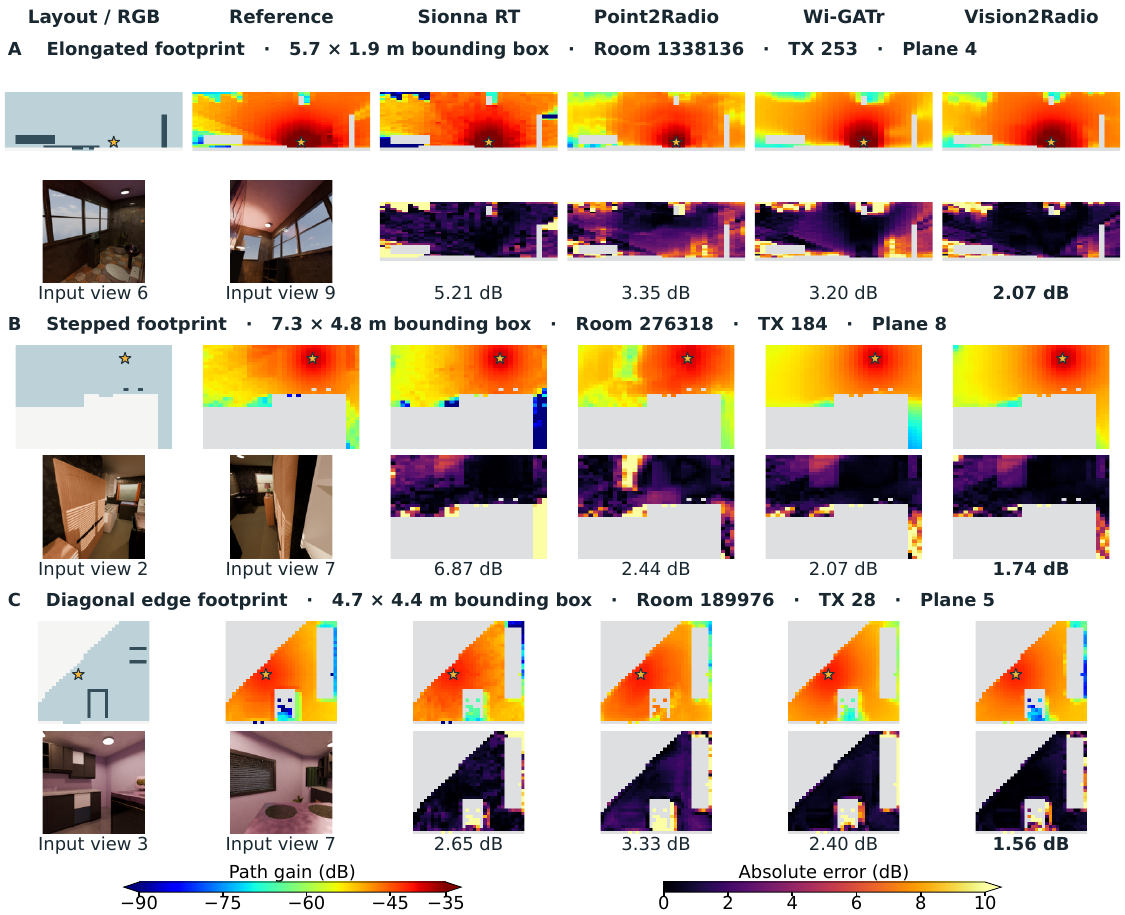}
\medskip\par
\begin{minipage}[c]{.45\linewidth}\includegraphics[width=\linewidth]{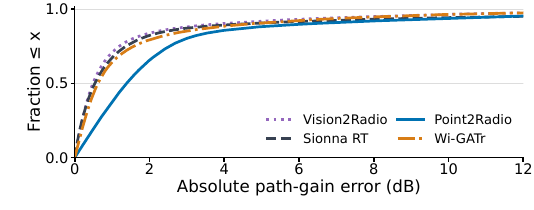}\end{minipage}\hfill
\begin{minipage}[c]{.51\linewidth}\small\raggedright \textbf{Across the 53 test rooms.} The cumulative fraction uses all 213,139 positive-reference cells in the original sampled evaluation. At the 90th percentile the absolute error is 3.76~dB for Vision2Radio, 4.40 for RT, 4.60 for Wi-GATr and 6.12 for Point2Radio.\end{minipage}
\caption{\textbf{Zero-shot path gain across three floor layouts.} The top row of each example shows the reference floor mask and the PG fields; blue-gray denotes floor and dark marks show solid interiors on that plane. The gold star marks the TX. The lower row shows two of the calibrated RGB inputs and the absolute error for each predictor. Layouts preserve the physical aspect ratio; all maps in a row share the same orientation. Gray PG cells are outside the mask or have zero reference gain. All PG panels use the Fig.~3 scale ($-90$ to $-35$~dB); error colors saturate at 10~dB. Labels below the error maps report MAE over all positive-reference cells before display clipping. The predictors use the same photo reconstruction and RF queries.}
\label{v2rsupp:fig:dense-qual}
\end{figure}

Figure~\ref{v2rsupp:fig:dense-qual} illustrates three floor layouts on the Table~1 test split: a long narrow room, a stepped footprint with a deep recess, and a room with a diagonal boundary. We inspected the reference floor masks and screened scene--TX slices at height indices 2--8 using the original sampled queries. We compared 11 shortlisted slices densely with all three baselines. Within each layout group we show the slice with the largest Vision2Radio MAE reduction over the lowest-error baseline on the full slice. The accompanying CDF covers the entire sampled test set.

\clearpage
\subsection*{Directional spectra after scene-specific adaptation}
\begin{figure}[H]
\centering
\includegraphics[width=.94\linewidth]{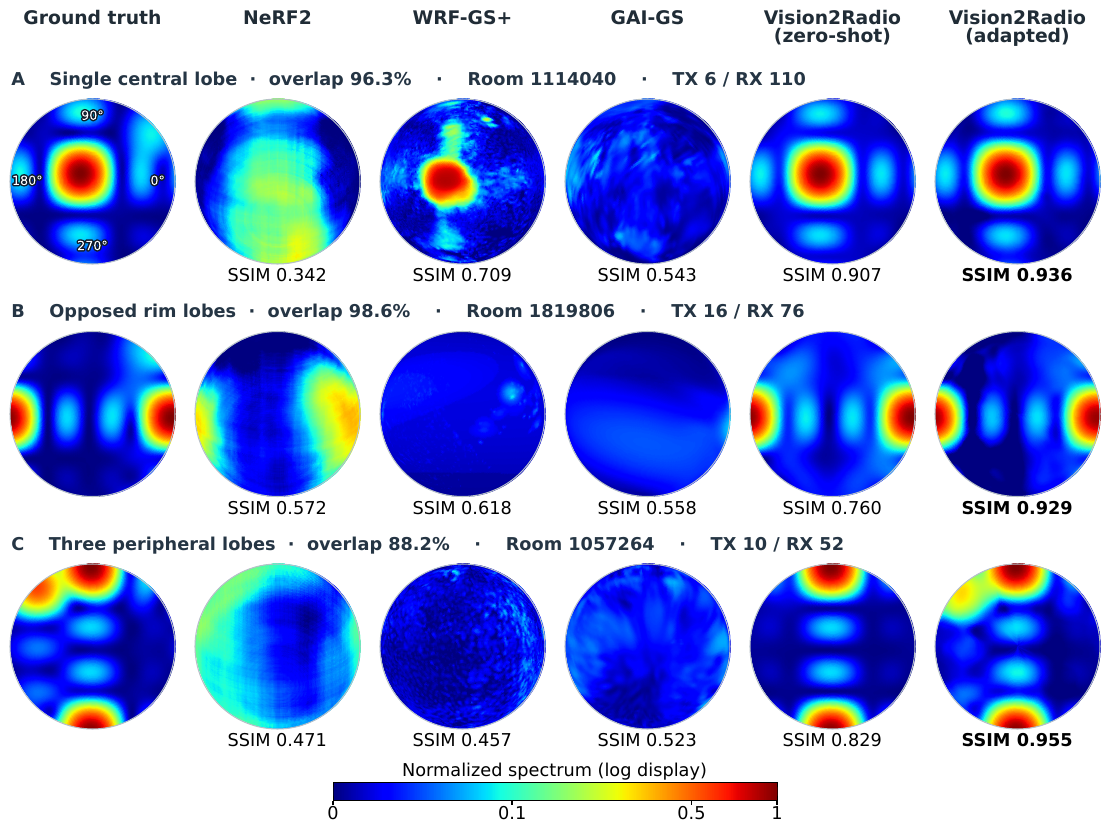}
\medskip\par
\begin{minipage}[c]{.49\linewidth}\includegraphics[width=\linewidth]{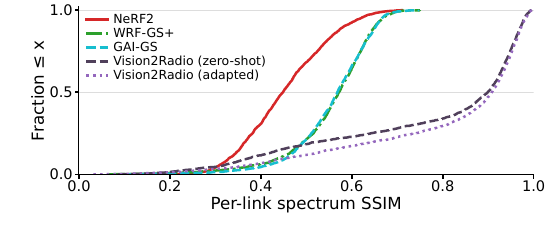}\end{minipage}\hfill
\begin{minipage}[c]{.47\linewidth}\small\raggedright \textbf{Across all eight adaptation rooms.} Across all 2,048 links, mean SSIM rises from 0.779 to 0.812 with adaptation (main-paper Table~2). Median SSIM rises from 0.899 to 0.908. The baseline medians are 0.449 for NeRF2, 0.572 for WRF-GS+ and 0.568 for GAI-GS.\end{minipage}
\caption{\textbf{Polar spectra after scene-specific adaptation on 512 support links.} Each row uses one held-out TX--RX pair. All methods use the receiver frame, polar projection, and color mapping of main-paper Fig.~3 and Fig.~\ref{v2rsupp:fig:v2r-path-examples}. Each prediction retains its original amplitude on the common scale. SSIM is computed before projection. Each room supplies 410 fitting and 102 internal-validation links. The methods match main-paper Table~2. Sionna RT uses the same reconstructed scene inputs as Vision2Radio on the separate Table~1 test queries (Fig.~\ref{v2rsupp:fig:v2r-path-examples}). The predicted/reference half-peak regions overlap by 96.3\%, 98.6\% and 88.2\% in rows A--C. These are lobes of the array response; multiple propagation paths can contribute to each lobe.}
\label{v2rsupp:fig:adapt-qual}
\end{figure}

The reference spectra in Fig.~\ref{v2rsupp:fig:adapt-qual} have one, two and three separated high-power regions. We threshold each spectrum at half its own peak on a $129\times129$ raster of the receiver disk. For counting lobes we retain eight-connected regions covering at least 0.5\% of the disk. For overlap we use the full thresholded masks. A central peak is within 0.35 disk radii of broadside. Among the 2,048 held-out links, we screen for adapted SSIM of at least 0.85, an improvement of at least 0.02 over the frozen model, and a lead above 0.05 over all three scene-specific baselines. Within each illustrated shape we select the largest predicted/reference mask overlap, choosing distinct rooms and prioritizing the rarer shapes. The CDF includes every held-out link.

\begin{figure}[H]
\centering
\includegraphics[width=\linewidth]{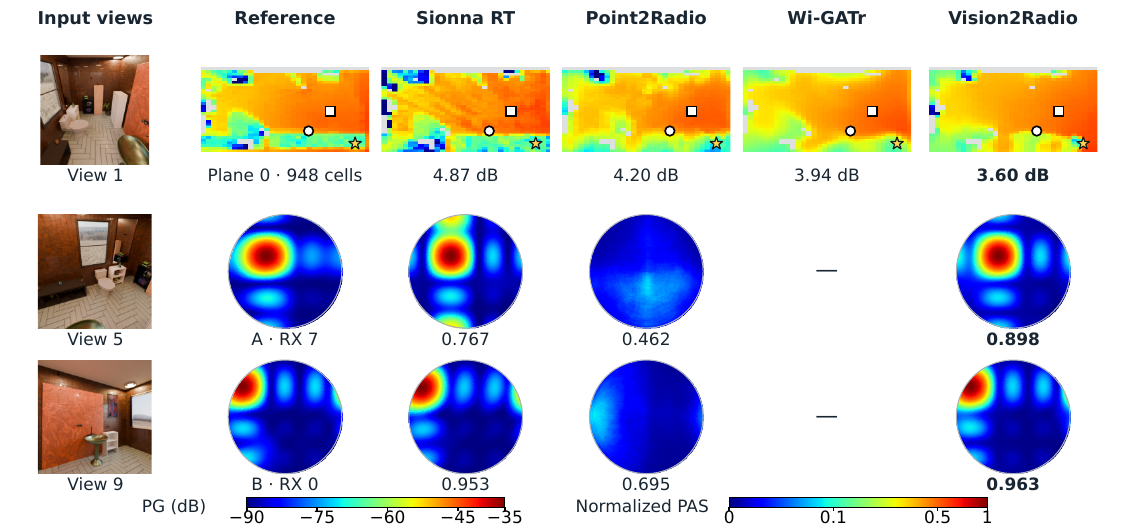}
\caption{\textbf{Paired PG and PAS in room 1028689, TX~0.} The left column shows three of the 12 input views. All methods use the same photo reconstruction and query coordinates. The upper row shows horizontal PG at height index 0 of 16 (zero-based). The star marks the TX; the circle and square mark the horizontal projections of receivers A and B. Labels give MAE on all positive-reference cells in the slice. The two lower rows show the receiver-local spectra with per-link SSIM. Dashes mark the Wi-GATr entries because its readout predicts scalar PG. As in main-paper Fig.~3, all PG panels span $-90$ to $-35$~dB. PAS azimuth increases counterclockwise from the right; the colorbar labels normalized power before the common log display transform. For this TX, Vision2Radio and RT reach 3.60 and 4.87~dB slice MAE; A is RX~7 and B is RX~0. Their reference half-peak regions are disjoint.}
\label{v2rsupp:fig:joint-first}
\end{figure}

\begin{figure}[H]
\centering
\includegraphics[width=\linewidth]{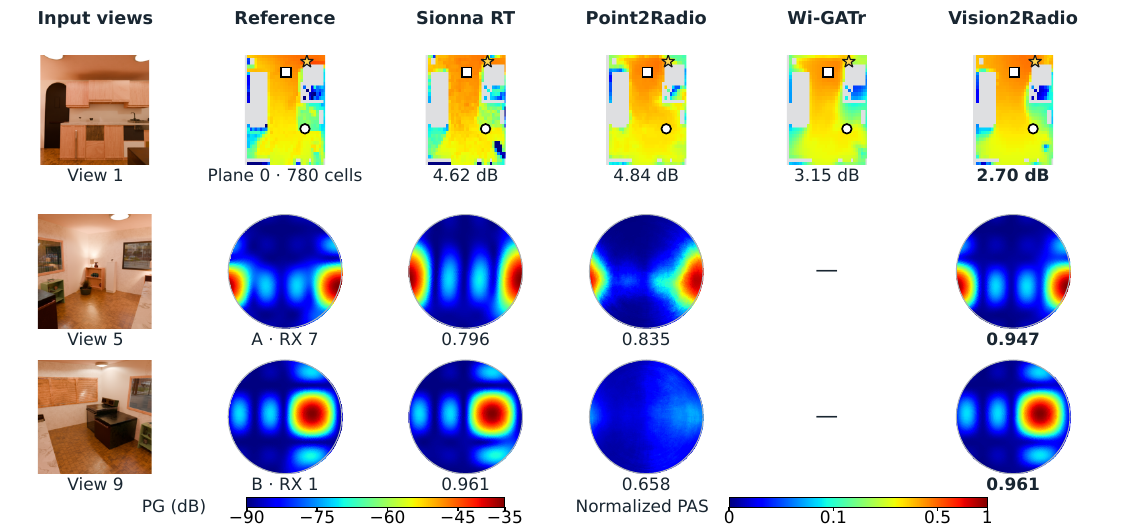}
\caption{\textbf{Paired PG and PAS in room 1515856, TX~0.} The same TX produces the upper PG field and both spectra. At height index 0, slice MAE is 2.70~dB for Vision2Radio and 4.62~dB for RT. The circle marks RX~7 and the square marks RX~1. At RX~7 Vision2Radio reaches 0.947 SSIM and RT 0.796. At RX~1 both exceed 0.96, and the reference half-peak region falls outside that of RX~7. Columns, masks and scales follow Fig.~\ref{v2rsupp:fig:joint-first}.}
\label{v2rsupp:fig:joint-second}
\end{figure}

\begin{figure}[H]
\centering
\includegraphics[width=\linewidth]{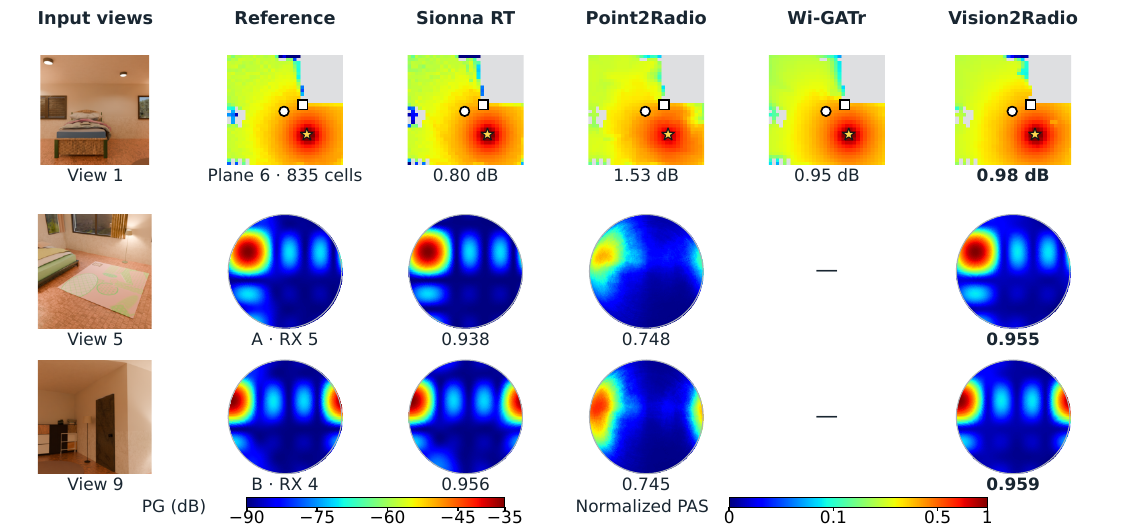}
\caption{\textbf{Paired PG and PAS in room 1693914, TX~128.} At height index 6, RT reaches 0.80~dB slice MAE and Vision2Radio 0.98~dB. The circle marks RX~5 and the square marks RX~4. Both links are direct-path dominant. On these links RT and Vision2Radio attain SSIM above 0.93 using the same reconstructed scene. Columns and scales follow Fig.~\ref{v2rsupp:fig:joint-first}.}
\label{v2rsupp:fig:joint-last}
\end{figure}

\clearpage
\VTwoSuppTopic{Matching both outputs in the same scene} Figures~\ref{v2rsupp:fig:joint-first}--\ref{v2rsupp:fig:joint-last} show all three room--TX pairs shared by the Table~1 PG and PAS query lists. To choose a PG height, we consider planes with at least 20 positive sampled cells at that TX. We select the plane with the largest MAE reduction over the lowest-error baseline on those sampled cells, then score all positive-reference cells in the plane for display. We also show two of the eight PAS receivers. Receiver A maximizes the Vision2Radio SSIM improvement over RT within the room at that TX. For B, we consider the remaining links on which Vision2Radio reaches SSIM of at least 0.85 and exceeds RT. We choose the reference half-peak mask with the smallest intersection-over-union with A, breaking ties by receiver index. The maps mark each RX by its horizontal projection. Both spectra use the recorded RX heights at the same TX. Scores refer to the displayed cells and links. Section~\ref{v2rsupp:sec:v2r-supp-paired} gives the all-room comparison.

\end{document}